\documentclass[10pt,twocolumn,letterpaper]{article}

\usepackage{cvpr}              %

\usepackage[T1]{fontenc}
\usepackage{microtype}
\usepackage{xspace}

\newcommand{\dataset}{SimNet++\xspace}
\newcommand{\method}{Ours\xspace}
\newcommand{\numscenes}{1006\xspace}
\newcommand{\numinstances}{189k\xspace}
\newcommand{\instancedensity}{2.88\xspace}
\newcommand{\numparts}{277k\xspace}
\newcommand{\numarticulations}{224,147\xspace}

\DeclareMathOperator*{\argmax}{arg\,max}

\definecolor{cvprblue}{rgb}{0.21,0.49,0.74}
\usepackage[pagebackref,breaklinks,colorlinks,allcolors=cvprblue]{hyperref}

\def\confName{CVPR}
\def\confYear{2027}

\title{\dataset: From Real Captures to Physically Interactive Worlds}

\author{Quan Meng \qquad Snehal Jauhri \qquad Angela Dai\\
Technical University of Munich\\[7pt]
\url{https://kaldir.vc.cit.tum.de/simnetpp}}

\makeatletter
\g@addto@macro\@maketitle{\vspace*{\dimexpr-\baselineskip-7pt}\begin{minipage}{\textwidth}
  \centering
  \includegraphics[width=\linewidth]{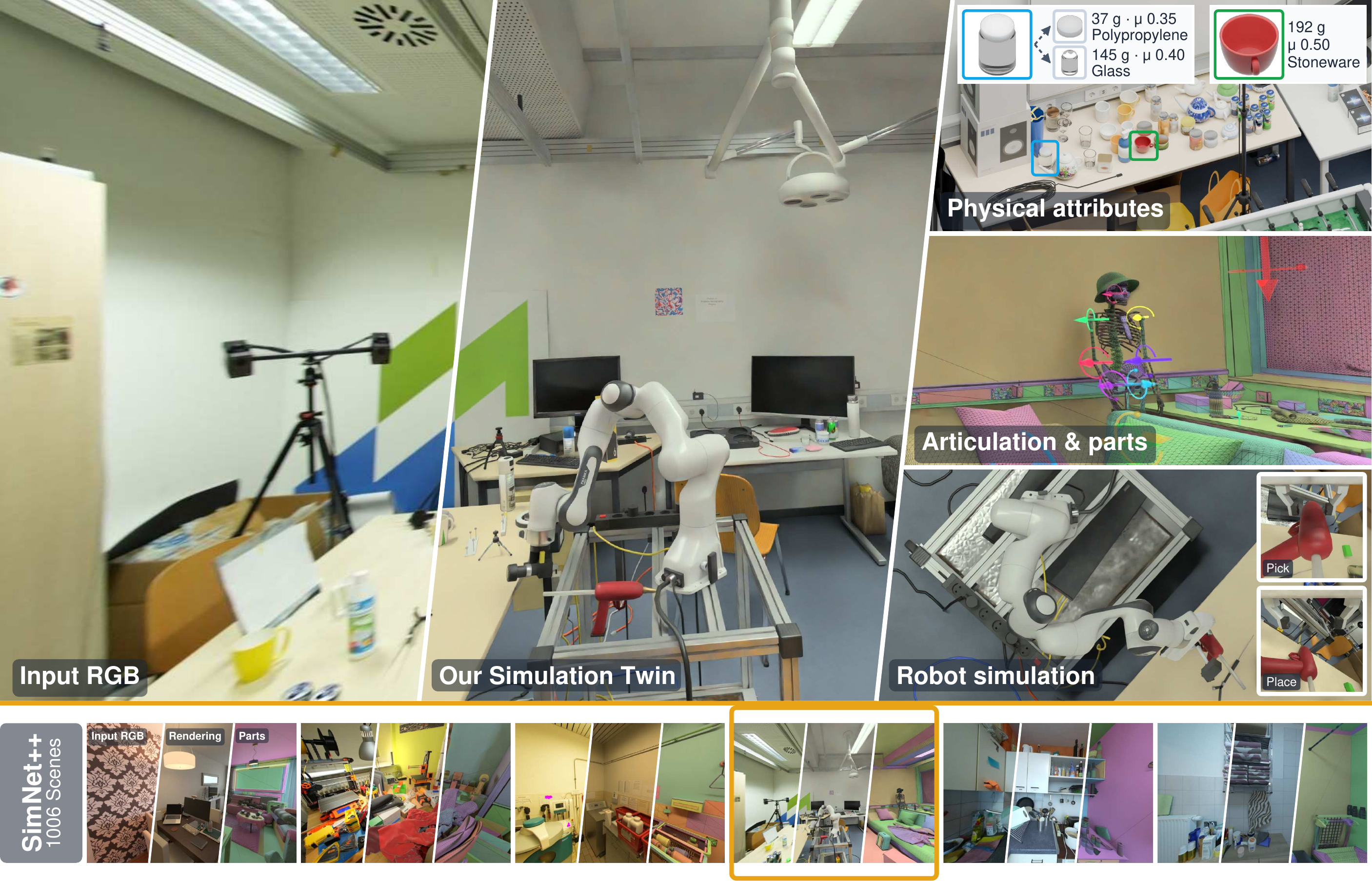}
  \captionof{figure}{\textbf{\dataset: physically interactive reconstructions of all \numscenes ScanNet++~\cite{yeshwanth2023scannet++} scenes.} We construct part-based scene programs reflecting real scene captures' object arrangements, articulation states, part decompositions, as well as inferred material and physical properties such as mass, friction, and grasps.}
  \label{fig:teaser}
\end{minipage}
\par\medskip
}
\AddToHook{build/column/before}{%
  \ifnum\value{page}=1
    \if@firstcolumn\else
      \def\@texttop{\vskip24pt}%
    \fi
  \fi}
\AddToHook{build/column/after}{\let\@texttop\relax}
\def\abstract{\iftoggle{cvprpagenumbers}{}{\thispagestyle{empty}}%
  \vspace*{-3pt}\centerline{\large\bf Abstract}\vspace*{3pt}\noindent\it\ignorespaces}
\makeatother

\begin{document}
\maketitle
\begin{abstract}
Real scenes capture how people use space through small objects, movable parts, and cluttered arrangements shaped by their interactions. 
Reconstructing these scenes requires recovering the detailed geometry as well as physical structure reflecting these complex arrangements in these real observations. 
We introduce \dataset, a dataset reconstructed from all \numscenes ScanNet++ scenes as physically interactive twins, with instance, part, articulation, material, and physical property annotations.
From a multi-view image capture of a scene, we reconstruct it as an editable, part-based scene program.
The scene programs are constructed by multimodal LLM agents orchestrated to create reusable part-based object programs specifying objects, parts, joints, and physical properties.
To achieve accurate alignment to the real observations, we introduce a part-aware geometric alignment to fit rigid alignment, joint states, and local nonrigid corrections.
To produce physically interactive reconstructions, we use observation-grounded physical refinement, combining visual, geometric, and physical checks to guide reconstruction at both object and scene levels, addressing penetration, instability, and articulation motion. 

\end{abstract}

\twocolumn[{\begin{minipage}{\textwidth}
  \centering
  \captionof{table}{\textbf{Comparison of 3D indoor scene datasets.}
  \dataset provides per-part geometry, semantics, and physical annotations representing real captured scene environments.
  }
  \label{tab:datasets}
  \footnotesize
  \setlength{\tabcolsep}{0pt}
  \begin{tabular*}{\textwidth}{@{\extracolsep{\fill}}*{13}{c}@{}}
    \toprule
    Source & Dataset & \#Scenes & \#Instances & Instance/m$^3$ & \#Parts & \#Articulation & Grasp & Deformables & Material & Mass & Friction & Geometry \\
    \midrule
    Scan & MultiScan~\cite{mao2022multiscan} & 117 & 9.14k & 0.76 & 5.13k & 3,049 & $\times$ & $\times$ & $\times$ & $\times$ & $\times$ & Mesh \\
     & ScanNet++~\cite{yeshwanth2023scannet++} & 1,006 & 111k & 1.59 & 0 & 0 & $\times$ & $\times$ & $\times$ & $\times$ & $\times$ & Mesh \\
     & Articulate3D~\cite{halacheva2025articulate3d} & 237 & 3.11k & 0.18 & 13.2k & 6,349 & $\times$ & $\times$ & $\times$ & $\checkmark$ & $\times$ & Mesh \\
    \midrule
    Synthetic & ReplicaCAD~\cite{szot2021habitat} & 90 & 2.83k & 0.11 & 2.7k & 2,340 & $\times$ & $\times$ & $\times$ & $\checkmark$ & $\times$ & Mesh \\
     & ProcTHOR-10K~\cite{procthor} & 10,000 & 752k & 0.23 & 650k & 225,432 & $\times$ & $\times$ & $\times$ & $\checkmark$ & $\times$ & Mesh + Code \\
     & BEHAVIOR-1K~\cite{li2023behavior1k} & 51 & 11.2k & 0.14 & 7.73k & 4,199 & $\times$ & $\checkmark$ & $\checkmark$ & $\checkmark$ & $\checkmark$ & Mesh \\
     & SAGE-10K~\cite{xia2026sage} & 10,000 & 565k & 1.29 & 0 & 0 & $\times$ & $\times$ & $\times$ & $\checkmark$ & $\times$ & Mesh \\
     & SceneSmith~\cite{pfaff2026scenesmith} & 210 & 18.1k & 0.77 & 1.34k & 1,031 & $\times$ & $\times$ & $\times$ & $\checkmark$ & $\checkmark$ & Mesh \\
    \midrule
    Scan & \dataset~(Ours) & \numscenes & \numinstances & \instancedensity & \numparts & \numarticulations & $\checkmark$ & $\checkmark$ & $\checkmark$ & $\checkmark$ & $\checkmark$ & Code \\
    \bottomrule
  \end{tabular*}
\end{minipage}
\bigskip}]
\section{Introduction}
\label{sec:intro}

Interactive 3D environments are fundamental to a wide range of applications in computer vision, ranging from embodied AI and robotics to mixed reality and industrial design.
Many of these applications require interaction with real spaces, making simulation re-creations of real environments critical for virtual re-creation of realistic conditions. 
In particular, real spaces reflect complex, cluttered object arrangements shaped by their use: for instance, an open suitcase and clothes spread across a bed suggest a space temporarily repurposed for packing.
Converting such real scenes into physically interactive twins would enable simulation grounded in these everyday conditions. 

Existing datasets provide complementary foundations for this goal (\cref{tab:datasets}).
ScanNet++~\cite{yeshwanth2023scannet++} captures detailed geometry and appearance, while Articulate3D ~\cite{halacheva2025articulate3d} adds part structure and articulation annotations to captured scenes.
Generated environments such as ProcTHOR~\cite{procthor}, SceneSmith~\cite{pfaff2026scenesmith} and SAGE~\cite{xia2026sage} provide embodied simulation at scale.
However, their layouts and object arrangements are synthesized from procedural rules or generative priors, making it difficult to capture the cluttered arrangements produced in real scenes by everyday use. 
Our aim is to complement these datasets by instead grounding editable simulation in real captured environments to reflect this complexity.

We introduce \dataset, a dataset of physically interactive reconstructions of all \numscenes ScanNet++~\cite{yeshwanth2023scannet++} scenes, preserving their captured object configurations and annotated with physical attributes, such as density, friction, and grasps.
A scene is input as its posed multi-view RGB image captures (optionally, also any depth measurements of the scene), from which we construct a part-based scene program specifying object and part hierarchies, joints, visual materials and inferred physical properties.

\begin{figure*}[t]
  \centering
  \includegraphics[width=\textwidth]{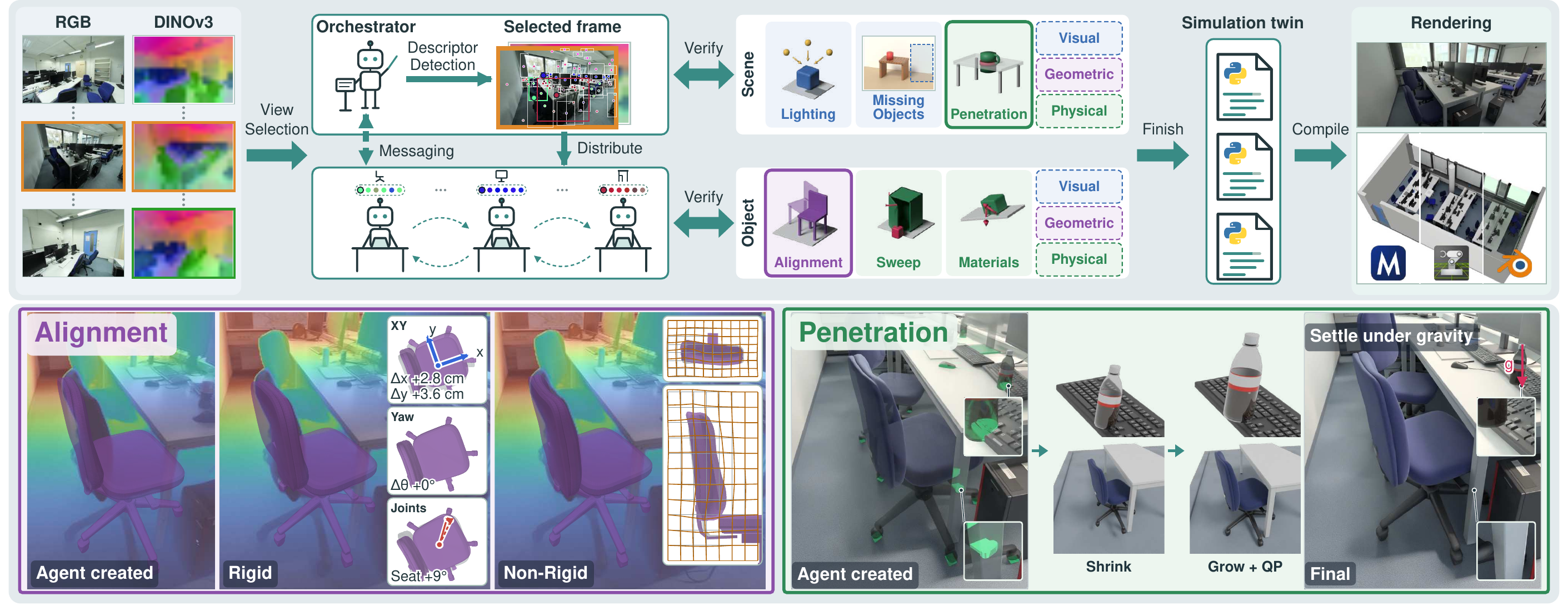}
  \caption{\textbf{Reconstructing interactive simulation scenes from real captures. } Top: an orchestrator agent discovers objects and retrieves relevant views using DINOv3 descriptor similarity, directing a team of object agents to construct reusable part-based object programs representing each identified object.
  Geometric, visual, and physical checks guide refinement to improve agreement with the input images and address physical inconsistencies such as inter-object penetration.
  Bottom: refinement shown on an office chair. Alignment fits a rigid pose, proposes joints, and then performs nonrigid local correction of parts. 
  Penetration repair separates intersecting objects, such as the chair and desk, and the bottle and keyboard, through a contact quadratic program.
  }
  \label{fig:overview}
  \vspace{-10pt}
\end{figure*}

To construct \dataset, we coordinate coding agents~\cite{anthropic2026opus55} that build reusable object programs
(\cref{fig:overview}). Objects are identified with view selection using compressed image descriptors~\cite{simeoni2025dinov3, cuttano2026insid3}. 
To construct physically interactive environments, our observation-grounded physical refinement combines visual, geometric, and physical simulation tests. 
Visual checks assess semantic completeness and appearance properties, identifying missing objects or parts as well as material and lighting parameters.
Geometric checks follow our part-aware geometric alignment to fit rigid pose and articulation joint states, followed by local nonrigid deformation for accurate part-based shape representation.
Finally, physical checks repair inter-object penetrations in complex object arrangements with a contact quadratic program, and check stability and articulation motion.

\begin{itemize}
    \item \dataset, physically interactive reconstructions of all \numscenes ScanNet++ scenes as editable, part-based programs reflecting real object arrangements, with part-based annotations of articulations, materials, and physical properties.
    \item Part-aware geometric alignment that fits object poses and articulation joints, followed by per-part nonrigid deformations to guide shape correction.
    \item Observation-grounded physical refinement that combines visual, geometric, and physical checks to address  penetration, instability, and articulations while maintaining consistency with captured observations.
\end{itemize}

\section{Related Work}
\label{sec:related}

\paragraph{3D Scene Datasets.}
Scene datasets provide captured observations and interactive environments with different
coverage of object structure and physical attributes (\cref{tab:datasets}).
ScanNet++~\cite{yeshwanth2023scannet++} captures real geometry and appearance with semantic and instance
annotations; Articulate3D~\cite{halacheva2025articulate3d} further annotates parts,
articulation and connectivity.
ProcTHOR~\cite{procthor}, SAGE-10K~\cite{xia2026sage} and SceneSmith~\cite{pfaff2026scenesmith} provide procedural or agent-synthesized environments for embodied
simulation, while BEHAVIOR-1K~\cite{li2023behavior1k}
provides physically and semantically annotated objects for everyday
activities.
\dataset complements them with editable, part-based scene programs grounded
in real object arrangements, including small objects, articulated parts,
materials and inferred physical properties.

\paragraph{3D Scene Generation.}
Scene generation constructs environments through procedural rules, learned priors
and agent-guided composition.
Infinigen~\cite{infinigen2024indoors,infinigen2023infinite} and ProcTHOR~\cite{procthor} generate assets and layouts through explicit
rules.
Learned priors from 3D scene data also support 3D generation~\cite{meng2025lt3sd, meng2026seen2scene}. 
Agentic systems have also been used to coordinate asset construction and scene composition through planning
and feedback~\cite{yang2024holodeck,yang2025sceneweaver,xia2026sage,pfaff2026scenesmith,zhou2026articraft}.
Our focus is reconstructing a particular captured environment, using its observed object inventory and configurations to constrain the resulting simulation scene.

\paragraph{Compositional Scene Reconstruction.}
Compositional methods combine captured observations with asset retrieval or generative
geometry to recover separate scene objects~\cite{xia2025drawer,ni2025decompositional,dong2026replicateanyscene,niu2026worldsculptgeneratingcompositionalworlds}.
Physical constraints further guide shape and spatial
refinement~\cite{ma2026rest3d,lee2026simuscene,xia2025holoscene}.
Modular construction~\cite{ranawaka2026simfoundry} and executable scene
programs~\cite{li2026scenix,li2026lego,hollis2026sceneagent} make object geometry
and layouts editable.
LiteReality-Agent~\cite{huang2026litereality} combines program authoring with visual verification and
simulation export; CoDimRecon~\cite{xie2026codimrecon} reconstructs articulated
and deformable assets with simulation-guided behavioral
revision.
Inspired by these agentic approaches, we combine geometric, visual, and simulation tests to guide refinement of part-based programs to represent a physically interactive scene, enabling addressing both visual discrepancies with input images as well as physical failures such as inter-object penetration in complex cluttered arrangements.

\section{Method}
\label{sec:method}

Given calibrated RGB images $\mathcal V=\{(I_v,K_v,T_v)\}_{v=1}^{N_V}$ of a
static scene and optional depth maps $Z_v$ registered to the corresponding images,
our task is to reconstruct an editable simulation scene that reproduces the observed
objects, their arrangements and their articulation states.
Here $N_V$ denotes the number of input views, $I_v$  an RGB image, $K_v$ its camera intrinsics, and $T_v$ its camera extrinsics.
Each available
$Z_v$ provides per-pixel depth for image $I_v$. For geometric refinement, we obtain
a world-space surface point set $\mathcal X$ from a supplied scan or by
back-projecting measured or estimated depth (via DepthAnythingv3~\cite{depthanything3}) $Z_v$ using $K_v$ and $T_v$.

We represent the output scene as $\mathcal S=(\mathcal P,\Theta)$, where $\mathcal P=\{P_k\}_{k=1}^{N_P}$ contains $N_P$ reusable object programs and $\Theta=\{(t_j,R_j,q_j)\}_{j=1}^{N_O}$ contains the states of $N_O$ instances.
For instance $j$, $t_j$ is its translation, $R_j$ its rotation and $q_j$ its vector of joint values. Its assigned program $P_{k(j)}$ defines part geometry, appearance, joint connections and physical properties, with $k(j)$ denoting its design index.
Repeated instances share a program template while retaining separate states in $\Theta$.
Unobserved structure and physical properties are inferred from the available evidence.

Coding agents construct $\mathcal P$ and $\Theta$, then revise them with visual, geometric and physical checks (\cref{fig:overview}). Visual checks compare renders
of $\mathcal S$ with $I_v$; geometric fitting uses $\mathcal X$ to propose pose,
joint and shape corrections; physical checks test contacts and simulated behavior
in $\mathcal S$. 

\subsection{Agentic Workflow}
\label{sec:workflow}

An orchestrator agent first identifies objects and parts in the input images $I_v$
and assigns an object agent to each distinct design, including the room structure.
Each object agent authors a reusable Blender program $P_k$ and the states of its instances in $\Theta$.
Objects share $P_k$ when they have the same instance template. Agents exchange dimensions and contact information to coordinate
neighboring objects. The assembled scene $\mathcal S$ compiles to Blender for
rendering and MuJoCo~\cite{todorov2012mujoco} for simulation. The orchestrator
reviews $\mathcal S$ and routes findings to the agents responsible for revising it.

To gather evidence for $P_k$, agents select image regions and pixel anchors in $I_v$, then retrieve other
views of the same objects and parts by matching compressed DINOv3~\cite{simeoni2025dinov3} pixel descriptors.
The returned per-view coverage, bounding boxes and confidence let agents choose views or original-resolution
crops (\cref{sec:supp-view-selection}).

\subsection{Visual Verification}
\label{sec:visual-verification}
We render $\mathcal S$ using camera parameters $(K_v,T_v)$ to obtain $\hat I_v$,
then compare $\hat I_v$ with $I_v$ to identify missing objects and appearance errors
(\cref{fig:overview}, top). The orchestrator checks
instance counts and locations, including small and partly occluded objects, and
compares materials and textures through color, highlights, transparency, pattern
scale and printed detail. It also checks for illumination incorrectly modeled as
surface color. Handles, openings, hinges and controls provide visible cues for
articulation and state. Missing objects add image boxes and descriptors to the
inventory; other findings identify the responsible program $P_k$ and the discrepancy.
Each finding retains view index $v$ so the revised scene can be compared with the
same $I_v$.

To address lighting discrepancies without changing geometry or materials, we fit
light-source strengths and colors using basis-image inverse lighting, as in
PhotoScene~\cite{Yeh_2022_CVPR}. Let $\mathcal R\subseteq\{1,\ldots,N_V\}$ be the
reviewed views, $N_R=|\mathcal R|$ their number, and $N_L$ the number of light sources.
For each view $v$ and source $\ell$, $L_{v\ell}$ is the linear RGB contribution
of that source in $\mathcal S$, rendered using $(K_v,T_v)$. We assign positive channel gains
$\mathbf g_\ell\in\mathbb R_{>0}^3$, shared across views, and write
$\mathbf g=\{\mathbf g_\ell\}_{\ell=1}^{N_L}$ for all gains. The relit image is
$\hat I_v(\mathbf g)=\mathcal D_v[\sum_{\ell=1}^{N_L}
\mathbf g_\ell\odot L_{v\ell}]$, where $\odot$ denotes channelwise multiplication
and $\mathcal D_v$ applies the fixed exposure and display mapping. We optimize
\begin{equation}
 \begin{aligned}
 \mathbf g^\star=\argmax_{\mathbf g>0}\;&\frac{1}{N_R}\sum_{v\in\mathcal R}
 \operatorname{PSNR}\!\left(I_v,\hat I_v(\mathbf g)\right)\\
 &-\alpha\sum_{\ell=1}^{N_L}(\tau_\ell-\bar\tau)^2.
 \end{aligned}
 \label{eq:light-rectification}
\end{equation}
The second term penalizes unequal source log-strengths $\tau_\ell$, so that no light is
amplified to compensate for appearance errors. Gains that improve agreement with $I_v$ are
incorporated into the corresponding $P_k$ (\cref{sec:supp-lighting}).

\begin{figure*}[t]
  \centering
  \includegraphics[width=\textwidth]{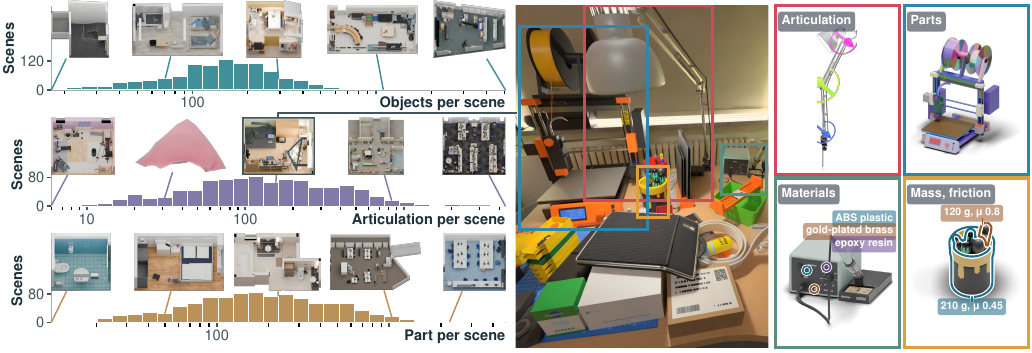}
  \caption{\textbf{Scene complexity and object annotations in \dataset.} Left: per-scene counts. Right: an example scene, showing its individual instances and their annotations for articulation joints (lamp), part decomposition (3D printer), materials (soldering station), and part masses and friction coefficients (cup holding screwdrivers).}
  \label{fig:dataset}
\end{figure*}

\begin{figure*}[t]
  \centering
  \includegraphics[width=\textwidth]{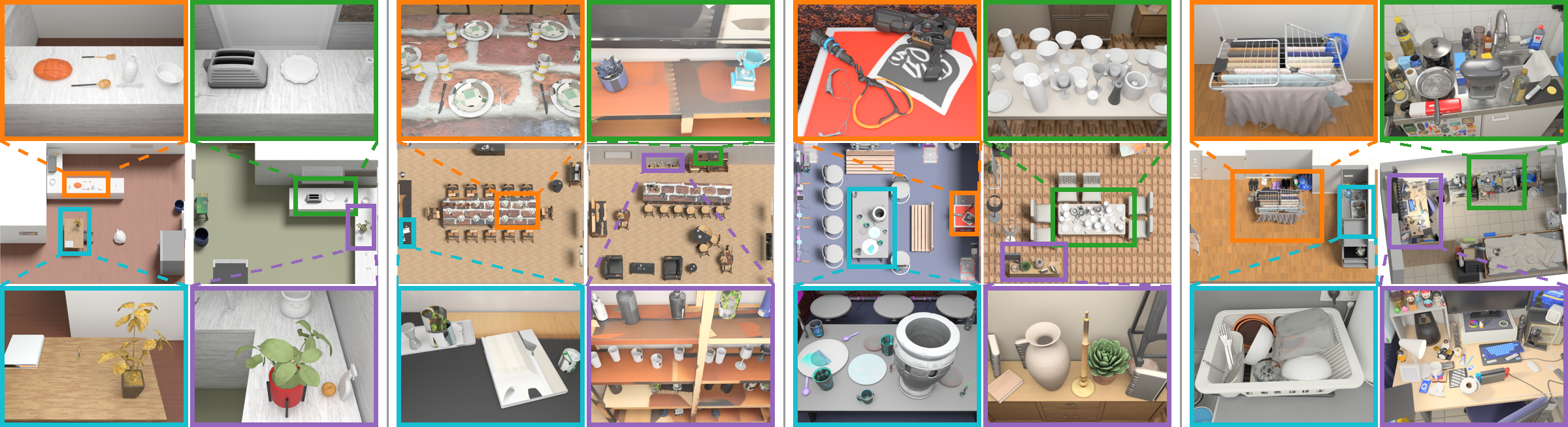}\par\vspace{2pt}
  {\footnotesize\newcommand\name[1]{\makebox[.24125\textwidth]{#1}}%
   \name{ProcTHOR}\hfill\name{SceneSmith}\hfill\name{SAGE}\hfill\name{\dataset (ours)}\par}
  \caption{Object arrangements in \dataset compared with synthetic scene datasets. \dataset reflects the clutter of the captured, lived spaces (e.g., dishes left to dry in a rack, laundry hung on a rack, and counters and desks crowded with stacked, overlapping and leaning objects), where synthetic scenes tend to set out objects neatly.}
  \label{fig:scene-eval}
\end{figure*}

\subsection{Geometric Verification}
\label{sec:geometry-verification}

We check that every part in $P_k$ has surface geometry and, when $\mathcal X$ is
available, fit its instances to these observed surfaces. We first fit their poses
and joint values in $\Theta$, then fit local shape corrections to the remaining
discrepancy (\cref{fig:overview}, bottom left). Programs are fitted independently,
with the rest of $\mathcal S$ fixed. The results are proposals for agents to review
before revising $P_k$ or its instance states.

For program $P_k$, we match points $x_i\in\mathcal X$ to generated surface samples
$y_i(\theta_k)\in\mathbb R^3$ using spatial proximity and surface-normal agreement.
The fitting vector $\theta_k$ collects the translations $t_j$, rotation angles about the
vertical axis from $R_j$, and joint values $q_j$ of instances with $k(j)=k$; forward
kinematics moves each sample with its part. For $N_M$ matched pairs, the alignment data term is
\begin{equation}
 E_{\mathrm{pose}}(\theta_k)=\frac12\sum_{i=1}^{N_M}
 w_i\big[n_i^\top(y_i(\theta_k)-x_i)\big]^2,
 \label{eq:layout-residual}
\end{equation}
where $n_i\in\mathbb R^3$ is the unit normal of the matched generated surface and
$w_i\geq0$ is its correspondence-confidence weight. We alternate correspondence updates
with regularized kinematic steps (\cref{sec:supp-alignment}).

With the proposed $\theta_k$ fixed, we fit a cubic B-spline free-form
deformation~\cite{rueckert1999nonrigid} to each part of each instance, in that part's
local frame, by smoothness-regularized least squares on the offsets of assigned points
from $\mathcal X$ (\cref{sec:supp-alignment}). The resulting surfaces and per-part
distances show where the geometry differs from $\mathcal X$. Agents inspect
these targets alongside $I_v$ before revising shared geometry in $P_k$.

\subsection{Physical Verification}
\label{sec:physical-verification}

We check the physical properties declared in $\mathcal P$, test each object's joints
on the object alone, and test the assembled scene $\mathcal S$ for penetration and unstable support.
Failures guide revisions to the responsible $P_k$ or instance states in $\Theta$.

Parts must declare their physical substance, density and friction. Volume-based
mass estimation requires closed solids and valid inertia. Prismatic joints must
declare bounds, and bounded components of $q_j$ must lie within their ranges.
Cable materials and models are checked, and both cable ends must
bind to existing bodies in $\mathcal S$. Simulated alone, each object's hinges and
slides must hold their values under gravity, sweep their declared ranges without
striking the object's own parts, and carry dry friction of at least their gravity
load. Simulating $\mathcal S$ under gravity measures changes to $(t_j,R_j)$ to assess
support and stability.

To resolve contacts between objects, we adjust instance placements in $\Theta$
across the assembled scene $\mathcal S$. We use a contact quadratic
program (QP), adapting S4R's~\cite{dou2026s4r} shrink-and-regrow procedure, to reduce
intersections while limiting changes to the layout. Selected collision
geometry is shrunk, then regrown~\cite{hu2015surface,ma2018packing} as placements are adjusted
(\cref{fig:overview}, bottom right). Visible surfaces retain their original size.

Let $u\in\mathbb R^{N_U}$ collect the accumulated translational and rotational
corrections to $(t_j,R_j)$ for movable instances, with $N_U$ motion degrees of freedom, and let
$\Delta u$ be the next correction. For $N_D$ active contact constraints,
$d\in\mathbb R^{N_D}$ contains signed collider gaps, negative for penetration,
and $G\in\mathbb R^{N_D\times N_U}$ is their Jacobian with respect to instance
motion. The linearized gaps after a step are $d+G\Delta u$. Each step solves
\begin{equation}
 \begin{aligned}
 \min_{\Delta u,\,\xi\geq0}\quad&\frac12\|u+\Delta u\|_M^2+
 \frac\beta2\|\xi\|_2^2\\
 \text{s.t.}\quad&d+G\Delta u+\xi\geq0,\quad
 |\Delta u|\leq\ell.
 \end{aligned}
 \label{eq:penetration-resolution}
\end{equation}
Here $M$ is a positive-definite metric weighting translation and rotation, the slack
$\xi\in\mathbb R^{N_D}$, penalized by $\beta>0$, admits contacts the linearized step cannot satisfy, and
$\ell\in\mathbb R_{>0}^{N_U}$ bounds each increment.

Penetration resolution and gravity settling form one rest step, taken once after each agent revision. The QP
separates intersecting instances, the separated scene settles under gravity, and the poses at which
bodies come to rest within the settling limits are written back to $\Theta$. The resulting scene is
checked and simulated without another rest step, so automatic corrections never alternate without an
agent's revision. Invalid properties, residual penetration, unstable bodies
and blocked joints return to the responsible agents for revision
(\cref{sec:supp-collision-alignment,sec:supp-checks}).

\section{\dataset Dataset}
\label{sec:dataset}
\begin{table*}[t]
  \centering
  \caption{\textbf{Reconstruction comparison.} 
  Compared to baselines, our method improves reconstruction quality in geometric fit and visual appearance  while reconstructing denser scenes with physical attributes.
  }
  \label{tab:main-results}
  \footnotesize
  \setlength{\tabcolsep}{1.5pt}
  \begin{tabular*}{\textwidth}{@{\extracolsep{\fill}}lccccccccccc@{}}
    \toprule
    & \multicolumn{3}{c}{Visual} & \multicolumn{4}{c}{Geometry} & \multicolumn{2}{c}{Physics}
      & \raisebox{-.5\dimexpr\normalbaselineskip+1.05ex+.03em\relax}[0pt][0pt]{Instances/m$^3$$\uparrow$} & \raisebox{-.5\dimexpr\normalbaselineskip+1.05ex+.03em\relax}[0pt][0pt]{Size (MB)$\downarrow$} \\
    \cmidrule(lr){2-4}\cmidrule(lr){5-8}\cmidrule(lr){9-10}
    Method & PSNR$\uparrow$ & SSIM$\uparrow$ & LPIPS$\downarrow$ & CD-obj.$\downarrow$ & CD-scene$\downarrow$ & Depth-obj.$\uparrow$ & Depth-scene$\uparrow$
      & Art./inst.$\uparrow$ & Pen.$\downarrow$ & & \\
    \midrule
    ReplicateAnyScene~\cite{dong2026replicateanyscene} & 7.08 & 0.34 & 0.77 & 18.58 & 35.77 & 8.76 & 3.88 & 0.00 & 56.88 & 1.28 & 939.55 \\
    WorldSculpt-Pred.~\cite{niu2026worldsculptgeneratingcompositionalworlds} & - & - & - & 7.38 & 11.11 & 28.94 & 29.11 & 0.00 & 67.89 & 1.16 & 2314.94 \\
    WorldSculpt-GT & - & - & - & 2.51 & 8.83 & 54.62 & 45.35 & 0.00 & 71.96 & 0.76 & 1463.81 \\
    Direct agentic prompting & 15.84 & 0.74 & 0.43 & 2.88 & 4.31 & 59.15 & 72.39 & 0.72 & 2.81 & 1.39 & \textbf{2.59} \\
    \midrule
    \textbf{\method} & \textbf{16.83} & \textbf{0.75} & \textbf{0.36} & \textbf{2.03} & \textbf{4.07} & \textbf{69.37} & \textbf{82.32} & \textbf{1.85} & \textbf{0.62} & \textbf{1.99} & 5.46 \\
    \bottomrule
  \end{tabular*}
\end{table*}

\begin{figure*}[t]
  \centering
  \includegraphics[width=\textwidth]{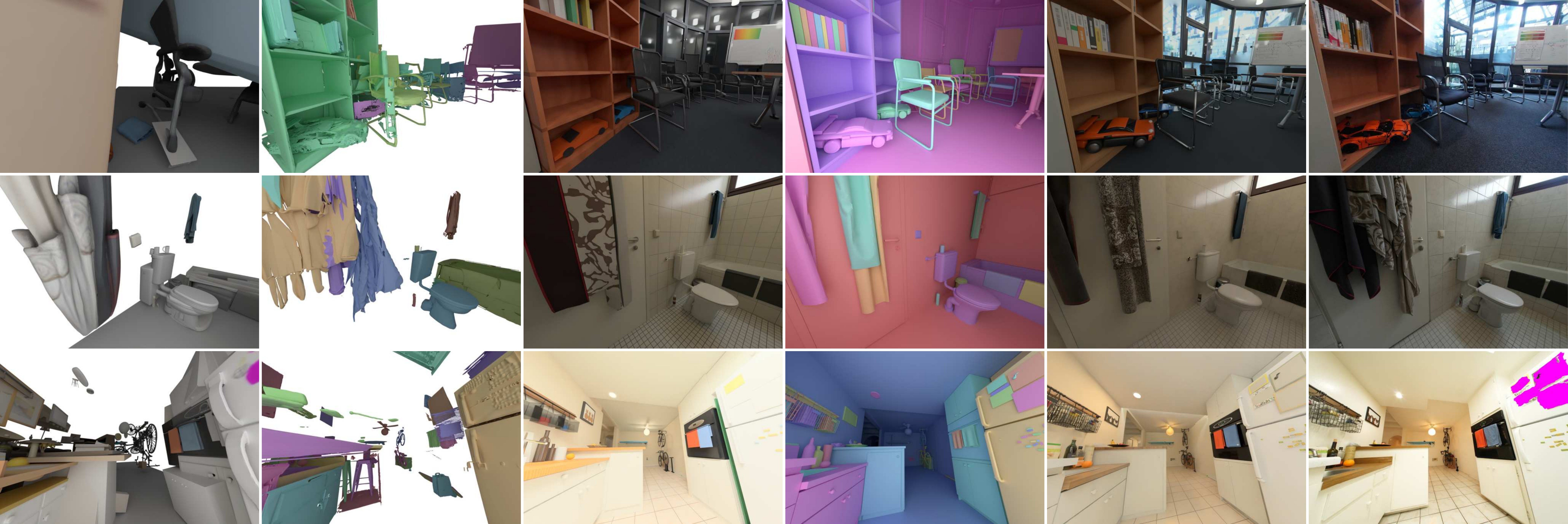}\par\vspace{2pt}
  {\footnotesize\newcommand\name[1]{\makebox[.16523\textwidth]{#1}}%
   \name{ReplicateAnyScene}\hfill\name{WorldSculpt-GT}\hfill\name{Direct agentic prompting}\hfill\name{Geometry (Ours)}\hfill\name{Ours}\hfill\name{GT}\par}
  \caption{\textbf{Reconstruction comparison on held-out views} compared with renders and held-out reference photographs from the GT (right). Direct agentic prompting uses Claude Opus 5.5 without our agent team or verification. WorldSculpt-GT uses GT masks and boxes as input. WorldSculpt-GT and Geometry (Ours), show reconstructed geometry colored by instance. Our reconstructions exhibit more accurate details (e.g., chair shapes in the top row, structure of stools in the bottom row).}
  \label{fig:qualitative-comparison}
\end{figure*}

We introduce \dataset, a dataset of editable simulation scenes reconstructed from
all \numscenes ScanNet++~\cite{yeshwanth2023scannet++} captures. The dataset connects
observed arrangements of real spaces (including small objects, movable parts and
shared supports) to the object structure and physical properties needed for
interaction. Each scene is provided as reusable object programs, an executable MJCF
model for simulation and a Blender instance manifest. Objects, articulated states
and physical properties can be inspected and edited within their captured scene
context.
For additional dataset information, we refer to the supplemental \cref{sec:supp-dataset}.

\paragraph{Representation and scale.}
\dataset contains \numinstances object instances, \numparts parts and
\numarticulations movable joints, with a mean density of \instancedensity
instances/m$^3$ (\cref{tab:datasets}). Each scene records instance placements and
joint states separately from its reusable object programs. Instances of the same
design share geometry and appearance assets, so edits to a shared program update
its instances consistently, while their poses and joint states remain individually
editable. The compiled models expose object and part identities, joints, support
relations, materials, mass and friction. \Cref{fig:dataset} shows the distribution
of scene complexity and examples of these annotations. The annotations describe
the reconstructed scenes: unobserved structure and physical parameters are inferred,
rather than manually measured ground truth. 

\paragraph{Construction and validation.}
We construct the dataset using the visual, geometric and physical checks in \cref{sec:method}, revising object programs to address discrepancies with the capture and physical failures in the assembled scene. Physical checks cover material properties, inertia, cable bindings and joint limits, followed by gravity
settling and joint-motion sweeps. A settled pose is adopted automatically only if
its translation changes by at most 1\,cm and rotation by at most 0.1\,rad,
while preserving contacts and introducing no new overlap. Unresolved motion and
blocked joints return to the agents for revision (\cref{sec:supp-checks}). 

\begin{table}[t]
  \centering
  \caption{\textbf{Physical validity} of ProcTHOR~\cite{procthor}, SAGE~\cite{xia2026sage}, SceneSmith~\cite{pfaff2026scenesmith} and \dataset (ours) across 100 scenes each.}
  \label{tab:scene-eval}
  \footnotesize
  \setlength{\tabcolsep}{2pt}
  \begin{tabular*}{\linewidth}{@{\extracolsep{\fill}}lrrrr@{}}
    \toprule
    Metric & \dataset (Ours) & ProcTHOR & SAGE & SceneSmith \\
    \midrule
    Free objects/scene & 75.0 & 46.5 & 67.0 & 64.9 \\
    Joints/scene & 110.7 & 24.4 & 0.0 & 5.1 \\
    \midrule
    Object stability $\uparrow$ & 89.8\% & 98.1\% & 34.0\% & 47.3\% \\
    Hinge stability $\uparrow$ & 99.0\% & 99.1\% & - & 92.6\% \\
    Penetration $\downarrow$ & 0.9\% & 0.2\% & 14.3\% & 2.8\% \\
    Joint collision $\downarrow$ & 6.8\% & 4.8\% & - & 14.1\% \\
    \bottomrule
  \end{tabular*}
\end{table}

\paragraph{Physical validity.}
To evaluate physical validity, we consider several fixed evaluation measures independent of our agentic verification.
We evaluate whether objects remain stable and parts can move without introducing
collisions. \Cref{tab:scene-eval} compares evaluated scenes from \dataset,
ProcTHOR-10K~\cite{procthor}, SAGE-10K~\cite{xia2026sage} and
SceneSmith~\cite{pfaff2026scenesmith} using a common evaluator. It measures initial
inter-object penetration, stability after 10\,s under gravity, and new collisions
during joint motion. A free body is stable if it translates by less than 5\,mm and
rotates by at most 0.01\,rad. A hinge is stable if its joint angle changes by at most
0.01\,rad. Prismatic joints only enter the joint-motion collision test.
Penetration is evaluated at a 1\,mm threshold. Cohort definitions and the full
protocol are in \cref{sec:supp-dataset-physics}.

On the evaluated scenes, \dataset contains approximately twice as many free
objects and seven times as many movable joints per scene as ProcTHOR. At this
complexity, its reported initial-penetration rate is 0.2\% and hinge stability is
99.1\%. Free-body stability is 81.6\%, compared with 98.1\% for ProcTHOR, 47.3\%
for SceneSmith and 34.0\% for SAGE. New collisions occur in 5.7\% of sampled
single-joint states. The separate metrics expose support and joint-clearance failures
that initial penetration alone does not capture. \Cref{fig:scene-eval}
illustrates the shared surfaces, racks and other supports in these arrangements.
\Cref{sec:supp-zero-shot} reports zero-shot picking with a frozen generalist policy.

\section{Experiments}
\label{sec:experiments}

We evaluate our reconstruction method that enables \dataset, ablate our agentic workflow and verification pipeline, and show robot demonstrations illustrating manipulation planning and zero-shot learned-policy evaluation in our scenes.
For \dataset construction from ScanNet++~\cite{yeshwanth2023scannet++}, we use Claude Opus 5.5~\cite{anthropic2026opus55},
with xhigh effort for the orchestrator agent and medium effort for object agents. 
For dataset construction, we use the calibrated DSLR images with LiDAR if available, and DA3~\cite{depthanything3} depth otherwise.
For comparisons with baselines, we use only DA3 depth, without LiDAR.
The evaluation scenes come from the 50-scene ScanNet++ NVS and semantic validation split; all methods in \cref{tab:main-results} are averaged over the same nine of them. 

\subsection{Compositional reconstruction evaluation}

\paragraph{Baselines.}
\Cref{tab:main-results} compares our method with
ReplicateAnyScene~\cite{dong2026replicateanyscene},
WorldSculpt~\cite{niu2026worldsculptgeneratingcompositionalworlds} and direct agentic prompting, where Claude Opus 5.5~\cite{anthropic2026opus55} is
instructed to reconstruct the scene from the input images using Blender scripts, without our agent team or verification.
WorldSculpt-Pred receives masks predicted by
SAM3~\cite{carion2025sam3segmentconcepts} and 3D bounding boxes from
DA3~\cite{depthanything3}. WorldSculpt-GT receives GT masks and 3D bounding
boxes. Both WorldSculpt variants exclude room structure and fixtures from their
inputs and evaluation to avoid background disturbance.

\paragraph{Metrics.}
PSNR, SSIM~\cite{1284395} and LPIPS~\cite{zhang2018perceptual} measure appearance on held-out images. Geometry is evaluated using one-way Chamfer distance (CD) from the LiDAR scan to the generated surface, reported at object (CD-obj.) and scene (CD-scene) levels. Since a one-way distance does not penalize additional generated geometry unsupported by the scan, we also report Depth-obj. and Depth-scene, the percentage of pixels within 5\,cm of LiDAR depth in panoramas from scanner stations, with equal category weighting for objects and pixel pooling for scenes.
Our method fits lighting and exposure on training views only.

Art./inst. counts movable non-base joints per object instance. Pen. is the
percentage of objects penetrating another object or the room shell by more than 1\,mm; for mesh-only deliveries it is
measured on the delivered meshes by winding number, against the delivered floor or, without one, the scanned floor. Inst./m$^3$
measures object density within a common scene volume, and Size measures the
delivered package. For our method, Size includes the programs and the texture and
material assets required for compilation.

\paragraph{Results.}
Our method has the best held-out appearance scores and the lowest scan-to-surface distances (\cref{tab:main-results}).
The gap to the compositional baselines is largest at scene level. Even with GT masks and boxes,
WorldSculpt-GT has a 2.2$\times$ higher CD-scene (8.83 vs.\ 4.07\,cm) and 37 points lower Depth-scene.
Direct agentic prompting is the strongest baseline, since it also writes scene programs from the same images.
Against it, our method lowers CD-obj.\ by 30\% (2.88 to 2.03\,cm) and LPIPS by 16\%,
and raises PSNR by 1.0\,dB and depth agreement by about 10 points for both objects and scenes.
These gains come from checking renders and geometry against the capture during construction.

Our scenes are also denser and more interactive. Compared with direct agentic prompting, they contain
43\% more instances per m$^3$ and 2.6$\times$ more movable joints per instance (1.85 vs.\ 0.72),
with 4.5$\times$ less initial penetration (0.62\% vs.\ 2.81\%).
Mesh-based baselines leave 57\% to 72\% of objects penetrating, since they do not resolve contacts between objects.
As programs reuse shared object assets, a scene only takes 5.46\,MB storage,
over 170$\times$ smaller than 0.9--2.3\,GB from mesh-based baselines.

\Cref{fig:qualitative-comparison} shows held-out views and corresponding reconstructions. Our approach maintains more accurate reconstructions in appearance, geometry, and clutter.

\subsection{Ablation studies}
\label{sec:ablations}

\begin{table}[t]
  \centering
  \caption{\textbf{Ablation over agentic workflow.} 
  Direct agentic prompting uses Claude Opus 5.5 without the agent team or verification; each row following removes a component from Ours. Rec: instances recovered (\%,
  box IoU $\geq$ 0.25); Scn: scanned scene surface $<$5\,cm of the reconstruction (\%); LPIPS: perceptual distance to held-out photographs; Art: movable joints per object.}
  \label{tab:pipeline-ablation}
  \footnotesize
  \setlength{\tabcolsep}{1.5pt}
  \begin{tabular*}{\columnwidth}{@{\extracolsep{\fill}}lccccc@{}}
    \toprule
    Variant & Rec.$\uparrow$ & Scn.$\uparrow$ & PSNR$\uparrow$ & LPIPS$\downarrow$ & Art.$\uparrow$ \\
    \midrule
    Direct agentic prompting & 27.5 & 80.3 & 14.54 & 0.460 & 0.48 \\
    Ours -- Agent Team & 34.4 & 80.8 & 16.26 & 0.392 & 0.20 \\
    Ours -- Visual Verification & 42.6 & 84.3 & 14.28 & 0.443 & 1.17 \\
    Ours -- Geometric Verification & 42.9 & 83.7 & 16.28 & \textbf{0.371} & \textbf{1.36} \\
    Ours -- Physical Verification & 42.3 & \textbf{85.4} & 15.95 & 0.413 & 1.01 \\
    \midrule
    \textbf{\method} & \textbf{46.7} & 85.2 & \textbf{16.43} & 0.373 & 1.00 \\
    \bottomrule
  \end{tabular*}
\end{table}

\paragraph{Agentic Workflow.}
\Cref{tab:pipeline-ablation} ablates the orchestrated agentic team and our various verifications. 
Direct agentic prompting uses the same model without the agent team or visual,
geometric and physical verification. All settings use the same images and cameras, and run within the same maximum time and token limit; DA3~\cite{depthanything3} inputs are supplied only for geometric verification.

The agent team matters most for completeness. The full method recovers 1.7$\times$ more instances than direct agentic prompting (46.7\% vs.\ 27.5\%),
and removing the team lowers recall by 12 points.
Object agents work on one object at a time with its retrieved views, so fewer objects are missed in cluttered scenes.
Each verification improves a different aspect. Without visual verification, PSNR drops by 2.2\,dB, the largest appearance loss,
as agents no longer compare renders with the photographs.
Geometric verification improves scene coverage, and physical verification also improves appearance (LPIPS 11\% lower).

\paragraph{Part-aware geometric alignment and physical repair.}
We evaluate part-aware alignment and physical repair on reconstructed drafts. 
Agent-created drafts fit the scan but are physically poor, with 23.6 penetrating pairs per scene and only 44.8\% stable free bodies (\cref{tab:alignment-ablation}).
The two stages solve different problems.
Part-aware alignment lowers CD by 18\% but does not reduce penetrations or improve stability.
Penetration repair alone cuts penetrations by 69\% and raises stability to 70.8\%, but loosens the fit.
Combining both keeps the strengths of each. It gives 72\% fewer penetrations and raises stability from 44.8\% to 80.5\%, while CD stays within 0.06\,cm of the draft.
Agent review keeps the repair close to the capture. Without it, repair moves objects far from their observed poses and CD rises to 6.11\,cm.
Without the least-motion pass, penetrations rise by 45\%.

\begin{table}[t]
  \centering
  \caption{\textbf{Ablation of alignment and physical repair.}
  Alignment alone leaves penetrations, while repair reduces them and improves stability.
  Each + row adds one stage to the agent-created drafts, and indented rows remove one component of that stage.
  Pen: penetrating pairs per scene ($\geq$1mm);
  Stab: free bodies stable after 10s under gravity (\%).
  }
  \label{tab:alignment-ablation}
  \footnotesize
  \setlength{\tabcolsep}{2pt}
  \begin{tabular*}{\columnwidth}{@{\extracolsep{\fill}}lccc@{}}
    \toprule
    Variant & Pen.$\downarrow$ & CD\,(cm)$\downarrow$ & Stab.\,(\%)$\uparrow$ \\
    \midrule
    Agent created & 23.6 & 1.00 & 44.8 \\
    \midrule
    \textit{+ Alignment} & 22.8 & \textbf{0.82} & 41.9 \\
    \quad $-$ Agent review & 22.8 & 0.88 & 39.8 \\
    \quad $-$ B-spline shape & 22.8 & 0.92 & 45.3 \\
    \midrule
    \textit{+ Penetration repair} & 7.4 & 1.23 & 70.8 \\
    \quad $-$ Shrink and regrow & 9.0 & 1.25 & 77.7 \\
    \quad $-$ Least-motion pass & 9.6 & 1.08 & \textbf{80.8} \\
    \quad $-$ Agent review & 9.8 & 6.11 & 76.9 \\
    \midrule
    \method{} & \textbf{6.6} & 1.06 & 80.5 \\
    \bottomrule
  \end{tabular*}
\end{table}

\subsection{Applications}

\paragraph{Robot manipulation.}
\begin{figure}[t]
  \centering
  \includegraphics[width=\linewidth]{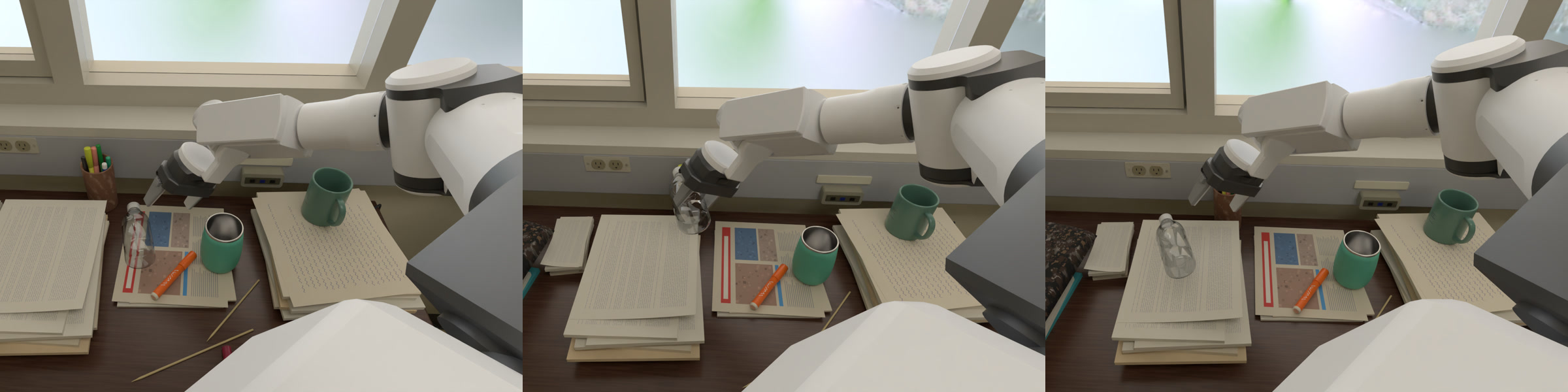}
  \caption{\textbf{Generating robot demonstrations in reconstructed scenes.} Rendered start, middle and end frames of an RB-Y1 rollout simulated in MuJoCo that picks and places a bottle (head camera).}
  \label{fig:robot-demos}
\end{figure}

We build a grasp library for manipulation planning.
RB-Y1 grasps are stored in each asset's local frame and reused across its
instances. A grasp is retained only if it holds the object in a simulated test,
and each grasp is annotated with the part it holds. The library contains
3.87 million grasps on 32.1 thousand objects and 74.1 thousand parts, counting
each asset once per scene. 
The reconstructed object and part structure supports articulated fixture
manipulation and object relocation.
Using the grasp library, cuRobo~\cite{curobo_v2_fast} plans RB-Y1 fixture-opening
and pick-and-place motions through MolmoSpaces~\cite{kim2026molmospaces}, executed in MuJoCo.
\Cref{fig:robot-demos} shows a pick-and-place rollout.

\paragraph{Zero-shot policy evaluation in realistic twins.}
\begin{figure}[t]
  \centering
  \includegraphics[width=\linewidth]{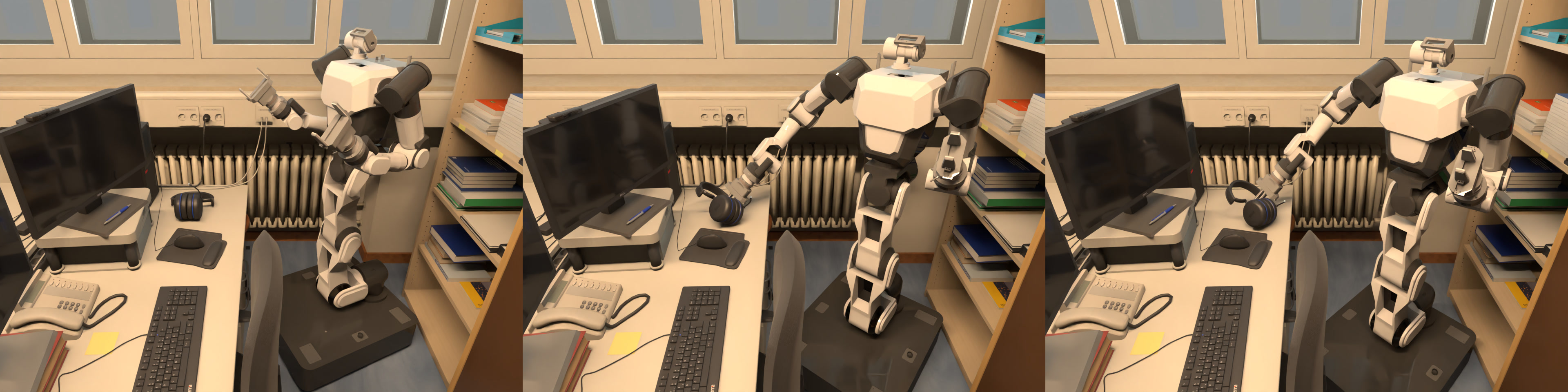}
  \caption{\textbf{Zero-shot picking with a pretrained robot policy.} A pretrained MolmoBot RB-Y1 policy picks up headphones in a
  \dataset scene; rendered start, contact and lift frames of the recorded rollout.}
  \label{fig:robot-policy}
\end{figure}

Since \dataset scenes are reconstructed from real captures, they keep the clutter and object arrangements of real indoor spaces.
This makes them a closer proxy for the real world than synthetic layouts, so they can serve as test environments for pretrained policies.
We run the released MolmoBot RB-Y1 multitask checkpoint
(\texttt{allenai/MolmoBot-RBY1Multitask})~\cite{deshpande2026molmobot} zero-shot,
with the instructions ``Pick up the mug'' and ``Pick up the headphones''.
In both episodes, the robot approaches the desk and lifts the requested object,
holding it through the end of the episode (\cref{fig:robot-policy}). Details are in
\cref{sec:supp-policy-rollouts}.

\section{Conclusion}
\label{sec:conclusion}

We introduced \dataset, a collection of editable simulation scenes reconstructed from all \numscenes ScanNet++ captures. The dataset represents real-world clutter, movable parts and shared supports through reusable object programs with instance-specific poses and joint states. Our agentic approach combines visual, geometric and physical verification to guide program revisions, using part-aware alignment and least-motion penetration repair to address discrepancies with the capture and inter-object conflicts. The resulting scenes support robot interaction and data generation within the configurations of captured real spaces.

\clearpage
\paragraph{Acknowledgements.} This work is supported by the ERC Starting Grant SpatialSem (101076253).

{
    \small
    \makeatletter\AtEndEnvironment{thebibliography}{\xdef\mainbibcount{\the\c@NAT@ctr}}\makeatother
    \bibliographystyle{ieeenat_fullname}
    \bibliography{main}
}

\clearpage
\appendix
\section{Implementation Details}
\label{sec:supp-implementation}

\begin{table*}[t]
\centering
\caption{\textbf{Verifications.} Visual, geometric and physical checks (\cref{sec:visual-verification,sec:geometry-verification,sec:physical-verification}) at object level, which judge one object program and report to its agent, and at scene level, which judge the whole scene. Unmarked checks report errors that must be resolved, and $^\dagger$ marks advisory warnings.}
\label{tab:all-checks}
\footnotesize
\setlength{\tabcolsep}{3pt}
\renewcommand{\arraystretch}{1.1}
\begin{tabular}{@{}llcp{0.8\linewidth}@{}}
\toprule
\textbf{Level} & \textbf{Type} & \textbf{Icon} & \textbf{Function} \\
\midrule
Object & Visual & \raisebox{-.4\height}{\includegraphics[height=2.4em]{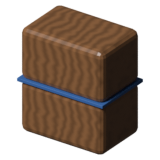}} & \textbf{Texture fidelity}$^\dagger$: materials, textures, print and photographed wear, never invented \\
 &  & \raisebox{-.4\height}{\includegraphics[height=2.4em]{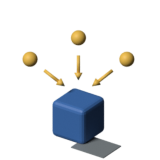}} & \textbf{No baked illumination}$^\dagger$: illumination baked into surface colour \\
 &  & \raisebox{-.4\height}{\includegraphics[height=2.4em]{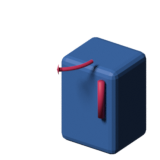}} & \textbf{Functional cues}: handles, openings, controls and state cues \\
\cmidrule{2-4}
 & Geometric & \raisebox{-.4\height}{\includegraphics[height=2.4em]{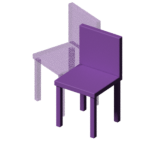}} & \textbf{Alignment}$^\dagger$: instance layout and joint values fitted to the input geometry; per-part input distances \\
 &  & \raisebox{-.4\height}{\includegraphics[height=2.4em]{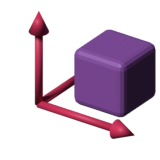}} & \textbf{Nonempty parts}: each part contains surface geometry \\
\cmidrule{2-4}
 & Physical & \raisebox{-.4\height}{\includegraphics[height=2.4em]{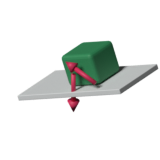}} & \textbf{Material properties}: every surface has a material with positive density and friction \\
 &  & \raisebox{-.4\height}{\includegraphics[height=2.4em]{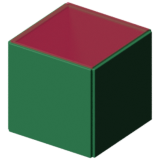}} & \textbf{Closed solids}: volume-density meshes bound a valid solid \\
 &  & \raisebox{-.4\height}{\includegraphics[height=2.4em]{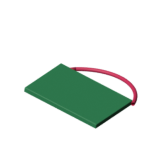}} & \textbf{Inertial geometry}: geometry admits valid MuJoCo inertia \\
 &  & \raisebox{-.4\height}{\includegraphics[height=2.4em]{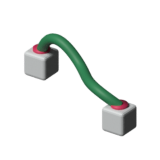}} & \textbf{Cable declarations}: centerlines, rod materials and endpoint bindings are valid \\
 &  & \raisebox{-.4\height}{\includegraphics[height=2.4em]{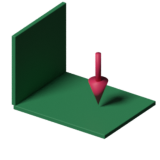}} & \textbf{Fixed scene root}: a consistently named root without a floating joint \\
 &  & \raisebox{-.4\height}{\includegraphics[height=2.4em]{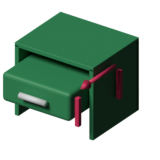}} & \textbf{Bounded prismatic joints}: prismatic joints declare limits \\
 &  & \raisebox{-.4\height}{\includegraphics[height=2.4em]{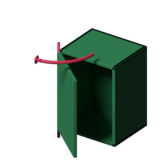}} & \textbf{Joint values}: finite and inside their ranges \\
 &  & \raisebox{-.4\height}{\includegraphics[height=2.4em]{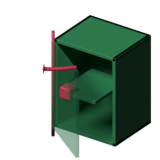}} & \textbf{Joint obstruction}: joints sweep their ranges without new penetration \\
 &  & \raisebox{-.4\height}{\includegraphics[height=2.4em]{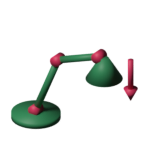}} & \textbf{Joints hold still}: hinges and slides keep their values while the scene settles \\
 &  & \raisebox{-.4\height}{\includegraphics[height=2.4em]{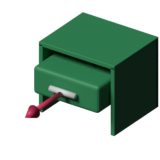}} & \textbf{Joint friction}: dry friction is positive and at least the gravity load \\
\midrule
Scene & Visual & \raisebox{-.4\height}{\includegraphics[height=2.4em]{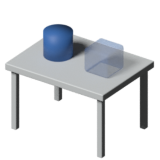}} & \textbf{Object completeness}: instance counts, small and occluded objects included \\
 &  & \raisebox{-.4\height}{\includegraphics[height=2.4em]{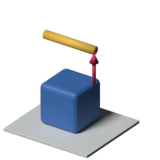}} & \textbf{Light calibration}: per-source RGB gains fit to the photographs raise PSNR under 0.25 dB \\
\cmidrule{2-4}
 & Physical & \raisebox{-.4\height}{\includegraphics[height=2.4em]{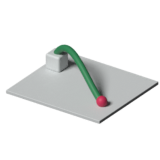}} & \textbf{Bound cable ends}: both ends of every cable bind a body of the scene \\
 &  & \raisebox{-.4\height}{\includegraphics[height=2.4em]{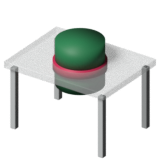}} & \textbf{Penetration}: least-motion separation after each render; no solids, sheets or collision shapes pass into one another \\
 &  & \raisebox{-.4\height}{\includegraphics[height=2.4em]{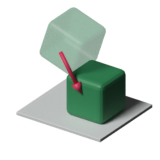}} & \textbf{Gravity stability}: no free body that shifts over 5 mm or turns over 0.01 rad stays unsettled \\
\bottomrule
\end{tabular}
\end{table*}

This section describes the view selection, lighting, alignment and penetration repair of \cref{sec:method} in more
detail. It also covers how we model deformable objects and textures, and it lists all verification checks.

\subsection{View Selection}
\label{sec:supp-view-selection}

To gather evidence for an object, an agent retrieves other views of it by matching pixel descriptors across the input
images. We use frozen DINOv3~\cite{simeoni2025dinov3} pixel descriptors, remove their positional bias following
INSID3~\cite{cuttano2026insid3}, and compress them with a principal component analysis (PCA) computed over the whole
scene. Let $f_{vu}\in\mathbb R^{d_f}$ be the $\ell_2$-normalized descriptor at pixel $u$ of image $I_v$, where $d_f$ is
the descriptor dimension. For each pixel, we store the compressed descriptor $z_{vu}=U^\top(f_{vu}-\mu)\in\mathbb R^{d_c}$,
where $\mu\in\mathbb R^{d_f}$ is the mean descriptor of the scene and $U\in\mathbb R^{d_f\times d_c}$ contains the $d_c$
retained PCA directions.
An agent selects an anchor pixel on an object, and the descriptor of this pixel serves as a unit query
$a\in\mathbb R^{d_f}$. The retrieval score of pixel $u$ in view $v$ is
\begin{equation}
 s(v,u;a)=z_{vu}^\top(U^\top a)+\mu^\top a,
 \label{eq:correspondence}
\end{equation}
which approximates the original dot product $f_{vu}^\top a$ while only the compressed descriptors need to be stored.
For each object program $P_k$, we take the best score of its queries at each pixel and apply a softmax across all
object programs, so that each pixel is assigned to the program it matches best. From these assignments, we compute the
coverage, bounding box and an uncalibrated confidence score of each object in every view. Agents use these summaries to
choose which views $I_v$ to inspect, or to request crops at the original resolution, ranked by coverage or confidence.

\subsection{Lighting}
\label{sec:supp-lighting}

We model light sources in the same way as geometry, as parts of the object programs. An emitting surface sets the
Emission Strength of its Principled BSDF material in cd/m$^2$, and only the luminous part of a lamp, such as its face,
tube or bulb, emits light. A background agent models the light that enters through the windows by setting the Blender
world in the same unit. All emission is scaled by the fixed photographic exposure of \cref{sec:visual-verification}.
We read this exposure from the camera metadata, or from a per-scene exposure table written by the background agent when
the metadata is missing. To compare renders with photographs, the display mapping applies the exposure, a luminance
roll-off, sRGB encoding and pixel quantization before we compute the PSNR in \cref{eq:light-rectification}.

In \cref{eq:light-rectification}, we use the luminance weights $c=(0.2126,0.7152,0.0722)^\top$, so that
$\tau_\ell=\log(c^\top\mathbf g_\ell)$ is the log-strength of source $\ell$ and $\bar\tau=N_L^{-1}\sum_\ell\tau_\ell$ is
the mean over all sources. We set $\alpha=10^{-3}$. The gains start at one, are parameterized in log space and are
optimized with 300 Adam steps at a learning rate of 0.05. Gains that improve the agreement with the photographs are
written back to the lighting parameters of the corresponding object programs. If the optimized gains improve PSNR by
at least 0.25\,dB, the lighting is returned to the agents for another revision.

\subsection{Non-rigid Alignment}
\label{sec:supp-alignment}

Geometric verification first fits the pose and joint states $\theta_k$ of each object by minimizing
\cref{eq:layout-residual}, and then fits shape corrections for each part. Both fits compare the generated surface with
the observed points $\mathcal X$.

\paragraph{Pose and joint fitting.}
Each fit starts from the current object program and keeps the room and all other objects fixed. For each observed point
$x_i$, we select the generated surface sample $y_i$ with the highest similarity
$s(x,y)=\tfrac12e^{-\|x-y\|^2/\sigma^2}\,\tfrac{1+n_x^\top n_y}{2}$, which combines distance and normal agreement. When
photographic features~\cite{simeoni2025dinov3,cuttano2026insid3} are available, the constant factor $1/2$ is replaced by $(1+f_x^\top f_y)/2$, so that appearance
also contributes to the match. We then match $y_i$ back to its most similar observed point $x_i'$ and use
$w_i=s(x_i,x_i')$ as the weight of the correspondence. Points without a match and points with opposing normals receive
zero weight, so no hard distance threshold is needed.
With the matches and normals fixed within a step, the residuals are $r_i=n_i^\top(y_i(\theta)-x_i)$ and their Jacobian
is $J=\partial r/\partial\theta$. For the update, we use a modified Jacobian $\widetilde J$. It keeps the root roll and
pitch fixed, and it removes the root-yaw entries for points below a hinge with a near-vertical axis ($|a_z|>0.99$). In
this way, the motion of a part on a vertical hinge, such as a door, is explained by its hinge angle and not by turning
the whole object. With $W=\operatorname{diag}(w_i)$ and $H=\widetilde J^\top W\widetilde J$, each step solves the damped
system
\begin{equation}
 (H+\Pi+\Lambda)\Delta\theta=-\widetilde J^\top Wr-\Pi\delta,
 \label{eq:alignment-normal-system}
\end{equation}
where $\Lambda=\lambda\operatorname{diag}(H)+\epsilon I$ is the damping term and $\delta$ is the accumulated change of the
layout. The diagonal matrix $\Pi$ penalizes this change with weight $\nu^2/\sigma^2$ on the layout parameters, where
$\nu^2=\sum_iw_ir_i^2/\max(\sum_iw_i,10^{-9})$ is the weighted mean squared residual. Joint values are not penalized,
but they are clamped to their declared ranges.

\paragraph{Shape feedback.}
With the pose fixed, we fit a smooth displacement field to each part. We use one uniform cubic B-spline lattice per
part, defined in the part's frame over its bounding box, which is expanded by half the lattice spacing. Each point is
influenced by 64 control points. For $N_S$ assigned samples and $N_C$ control points, let
$B\in\mathbb R^{N_S\times N_C}$ be the basis weights at the undeformed locations, $D\in\mathbb R^{N_S\times3}$ the target
offsets and $L$ a matrix of differences between neighboring control points. The control displacements $C$ minimize
\begin{equation}
 E_{\mathrm{shape}}(C)=\|BC-D\|_F^2+\lambda_s\|LC\|_F^2,
 \label{eq:shape-feedback}
\end{equation}
where the first term fits the target offsets and the second term keeps the deformation smooth. Control points without
observed points in their support are fixed to zero, so unobserved regions do not move. When a part declares a symmetry
plane through its midpoint, mirrored control points are tied with opposite normal displacements, so the deformation stays
symmetric. We enforce both constraints inside conjugate-gradient solves. Between solves, we reassign each input point to
the nearest point on the current deformed surface, as long as it lies within the input reach of both the undeformed and
the deformed surface.

\paragraph{Settings.}
Correspondences use $\sigma=0.05$\,m with a search radius of $3\sigma$, and up to 500,000 confident depth points sampled
every 8 pixels. Pose fitting runs 30 rounds with 300,000 surface samples and 65,536 queries, uses $\lambda=10^{-2}$ and
$\epsilon=10^{-9}$, and bounds each step to 0.03\,m in translation and 0.05\,rad in rotation. Shape feedback uses a
lattice spacing of 0.07\,m, an input reach of 0.05\,m and at least 20 points per part, with $\lambda_s=10^{-4}N_S$ for
$N_S$ assigned points and 30 reassignment rounds of 40 conjugate-gradient steps each.
The fitted shapes serve only as feedback for the agents. Each agent decides whether to edit its object program to follow
them, so the programs stay part-based and editable.

\subsection{Penetration Resolution}
\label{sec:supp-collision-alignment}

Physical verification removes penetrations between objects with the contact QP of \cref{eq:penetration-resolution}. We
adapt the shrink-and-regrow contact correction of S4R~\cite{dou2026s4r}, including its rotational formulation. Every
top-level object except the room shell may translate and rotate about the vertical axis, while joint values, roll and
pitch stay fixed. The QP steps accumulate in the displacement $u$. The motion norm in \cref{eq:penetration-resolution}
is $\|z\|_M^2=z^\top Mz$ with the per-body metric
\begin{equation}
 M_b=m_b\operatorname{diag}(I_3,R_b^2I_3),
 \label{eq:motion-metric}
\end{equation}
where $m_b$ is the volume of the collider bounding box (at least $10^{-6}$\,m$^3$) and $R_b$ is the reach of the collider
from the root origin. The factor $R_b^2$ measures rotation by the displacement it causes at the reach of the body, so
that translation and rotation are weighted on a common scale. The slack $\xi$ allows for linearized contacts that cannot
all be satisfied at once. For a fixed $\Delta u$, its optimal value is $\xi=[-d-G\Delta u]_+$. Substituting it gives the
least-motion objective
\begin{equation}
 \tfrac12\|u+\Delta u\|_M^2+\tfrac\beta2\|[-d-G\Delta u]_+\|^2.
 \label{eq:separation-objective}
\end{equation}
We solve this problem with Clarabel~\cite{goulart2024clarabel} and set $\beta=10^6\max(\max_i|M_{ii}|,10^{-12})$. If the solver fails, the step is
skipped.

Shrinking only affects the collision geometry, and the rendered geometry keeps its full size. For each pair of bodies
that penetrate by more than 1\,mm, the body with the smaller reach from its subtree center of mass receives its own
collision copy, with scaled part origins and joint attachment points. This copy shrinks by a factor of 0.95 per round,
for at most 60 rounds and to no less than 0.2 of its size. It then regrows in steps of 5\,mm on its surface, with a QP
step after each, so that the objects move apart as they return to full size.
The contact distances $d$ come from the MuJoCo collider distances. Every penetrating contact keeps its own row in the
QP. Non-penetrating contacts are grouped by body pair, rounded normal and side, and only the closest contact of each
group is kept. The gap $h=5$\,mm sets the contact radius to $2\sqrt3h$ and limits each step to $h$ in translation and
$h/R_b$ in rotation. Objects that stand on the floor keep their height on the floor plane. Once all objects are back at
full size, up to ten further QP steps, with $u$ reset to zero, give a final correction. Because the steps are finite,
some penetration can remain, and the scene checks report it to the agents.
The repaired poses are written back to the object programs only if the programs have not changed while the repair ran,
so agent edits and explicit overrides are never overwritten. Later layout and joint fits start from the repaired pose,
and their results remain proposals for the agents to review.

\begin{figure*}[t]
  \centering
  \includegraphics[width=\textwidth]{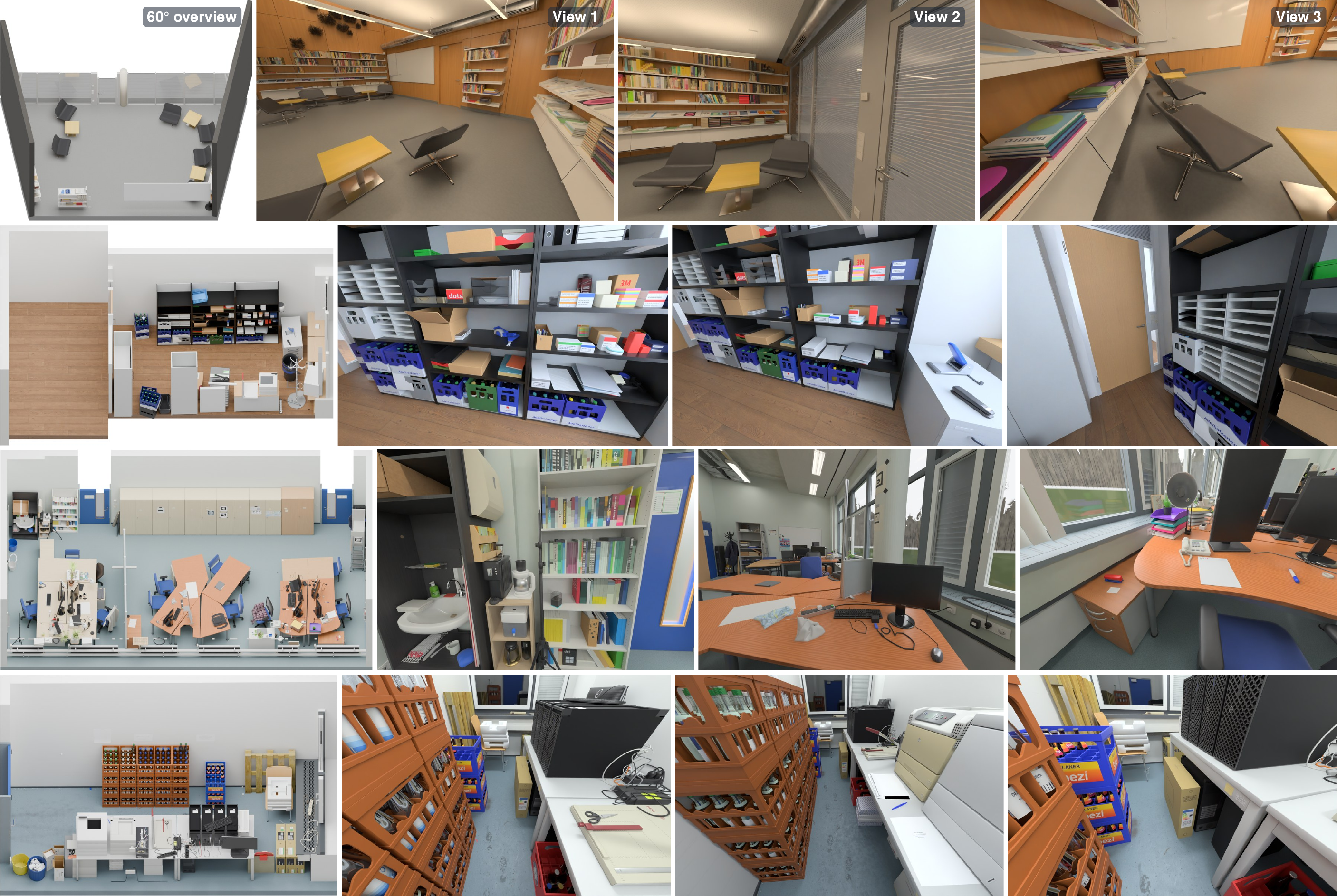}
  \caption{\textbf{Complex scenes reconstructed as editable programs.} Renders of the four scenes with the most loose objects resting on other objects, one per row. The
  first image shows the scene from 60\textdegree{} above the horizontal, with the ceiling and the near walls removed. The other
  three images are renders from the input cameras that show the most of these objects. Scenes are not
  drawn to a common scale.}
  \label{fig:supp-gallery}
\end{figure*}

\begin{figure*}[t]
  \centering
  \includegraphics[width=\textwidth]{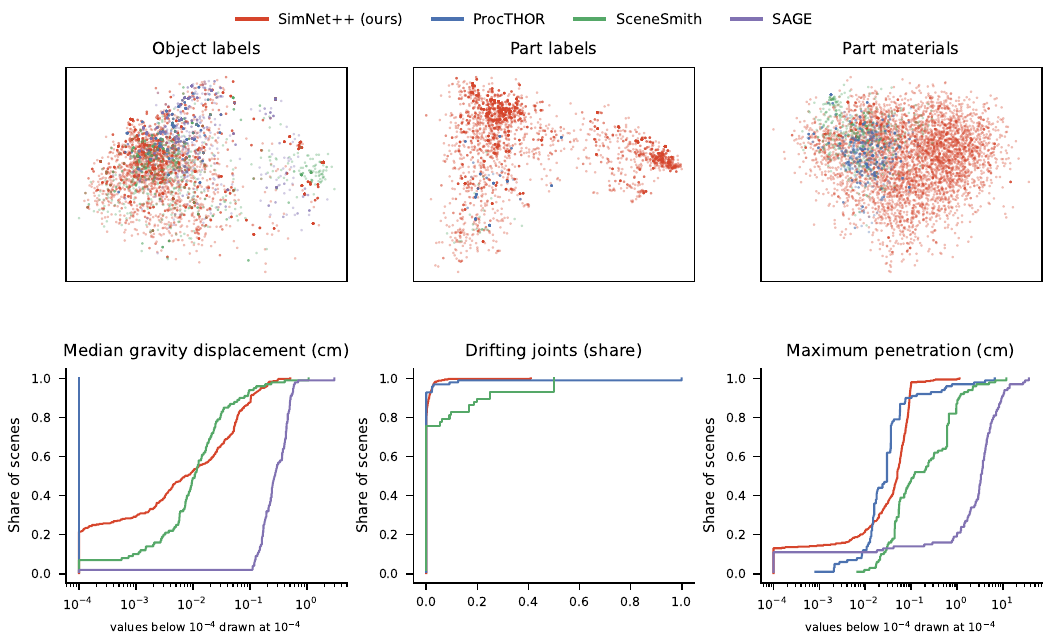}
  \caption{\textbf{Scene analysis.} Top: CLIP text embeddings of object labels, part labels and part materials of all
  four datasets, projected on one shared PCA plane. A wider spread means more diverse labels. Bottom: cumulative
  distributions over the physical-validity scenes of the per-scene median displacement under gravity, the share of
  joints that drift, and the maximum penetration. Lower values are better, so curves further left are better, and
  values below $10^{-4}$ are drawn at $10^{-4}$.}
  \label{fig:scene-analysis}
\end{figure*}

\subsection{Deformables}

\dataset also contains deformable objects, namely cables and cloth. We model cables as elastic rods whose ends are bound
to the parts they plug into. The export keeps the rods and their bindings in both MuJoCo and USD, and we simulate them
with the VBD solver~\cite{chen2024vbd} of Newton~\cite{newton2025} on a CUDA GPU. A cable is rejected if it loses either of its bindings.
For cloth, we follow the parametric panels, interfaces and stitches of GarmentCode~\cite{korosteleva2023garmentcode}, and infer the construction and
dimensions of each piece from the photographs. BoxMesh~\cite{jin2026inversedraping} and NVIDIA Warp~\cite{macklin2022warp} sew the panels together while keeping the seam
connectivity and the panel edge lengths. The PPF contact solver of ZOZO~\cite{ando2024cubic} then settles the sewn cloth, as well as sheets,
bags and pillows, on the reconstructed support colliders on one GPU. The export keeps the solved vertices, the sewn
structure, the unfolded UVs and a per-vertex rest position (\texttt{rest\_position}). Repeated designs share one pattern
with different poses per instance. Settling produces a plausible initial shape, but it does not reproduce every fold
seen in the photographs.

\subsection{Texturing}
\label{sec:appearance}

Each agent completes the appearance of its object program before the program enters the scene. Regular patterns and
legible lettering are drawn as UV images with code, which keeps them sharp and editable. For natural images, such as
photographs, paintings and art prints, we instead edit the intrinsic Base Color with Qwen Image 2.1~\cite{wu2025qwenimage}. We only do this on
surfaces that are flat or that can be unfolded as a sewing-pattern atlas. The texture canvas has a side length of
$1024\sqrt{A}$ pixels for a surface area of $A$\,m$^2$. This length is rounded up to a power of two, with at least 512
and at most 2048 pixels.
We take the photographed appearance from the view that shows most of the design, cropped to its instance. Photographic
pixels count as observed only where the view selection of \cref{sec:supp-view-selection} assigns them to this object
program. The editor receives the photograph and the surface mask. It removes lighting and occluders while keeping the
photographed scale, contrast and irregularities. A visual check then compares the result with the reference photograph.
Each design is edited once and only edited again if its shape, material or UVs change. Repeated designs share their
textures, and print that cannot be read keeps its layout without invented words.

\subsection{Verifications}
\label{sec:supp-checks}

\Cref{tab:all-checks} lists all visual, geometric and physical checks of
\cref{sec:visual-verification,sec:geometry-verification,sec:physical-verification}, grouped by level. Object-level checks
judge a single object program and report to its agent. They cover static rules, which are checked once the program
compiles, the alignment of the object with the rest of the scene fixed, and the joints of the object. Each joint must
hold still under gravity, sweep its range without obstruction, and carry dry friction that is at least its gravity load.
Scene-level checks judge the compiled scene and its renders. A check reports one error per finding, and all errors must
be resolved before an object program enters the scene or before the scene is complete. Warnings are advisory. Each check
result records the program revisions it checked, its evidence and its findings, and it is replaced as soon as the
program changes.

The joint checks simulate each object on its own, with only its own bodies at their authored poses. Its hinges and
slides first settle for 3\,s under gravity and must keep their values. Each joint range is then swept to detect new
contacts between the parts of the object. A hinge or slide with zero or negative dry friction, or with friction below
its gravity load, is reported as an error, together with the push needed to open it.
The scene-level gravity check settles the whole scene for at most 3\,s and records the peak and remaining displacement
of every instance and part. A free body that moves and comes to rest, below 2\,cm/s, within 10\,cm and 1\,rad of its
authored pose takes its settled pose, whatever its neighbours do; larger motion is reported to its agent. The written
poses are undone when the next check finds interpenetrations more than doubled and up by more than 20, or a body
compiled from them more than 5\,mm from where the simulation left it; undone poses are not written into that program
revision again.
Visual review compares saved pairs of photographs and renders from the same camera. Each finding must point to visible
evidence and is assigned to the object agent responsible for it.

\section{\dataset Dataset}
\label{sec:supp-dataset}

\dataset contains reconstructions of all \numscenes ScanNet++ scenes. This section gives further statistics of the
dataset, explains how we count the entries of \cref{tab:datasets} for each dataset, and describes the protocol of the
physical evaluation in \cref{tab:scene-eval}. Some evaluations use a subset of scenes, which we state for each of them.
Throughout, counts exclude the room shell. Objects include generated instances and loose rigid parts, parts are the
components of multi-part objects, and articulations are revolute, prismatic and continuous joints.

\Cref{fig:supp-gallery} shows the four scenes with the most loose objects resting on other objects, such as items on
desks, shelves and counters or stacked on one another, counted from the contacts of the compiled model at its initial
pose. Each row shows an overview of the scene and renders from the three input cameras that show the most of these
objects, weighted by inverse depth. We chose these scenes to illustrate complex object arrangements, so they do not
represent the average reconstruction quality.

\paragraph{Scene analysis.}
\Cref{fig:scene-analysis} complements the scene statistics of \cref{fig:dataset}. To compare the diversity of labels
across datasets, we embed the object labels, part labels and part materials of all four datasets with CLIP~\cite{radford2021clip} and project
them onto one shared plane. The part labels and part materials of \dataset are spread much more widely than those of
the reference datasets, whose generators draw from fixed asset vocabularies. The 4,896 part labels of \dataset lie at
an RMS distance of 0.26 from their centroid and the 4,720 part materials at 0.18, against at most 0.13 and 0.12 for the
reference datasets. For object labels, the spread is similar across datasets, with 0.22 for the 4,736 labels of
\dataset and at most 0.21 for the reference datasets.
The bottom row of \cref{fig:scene-analysis} shows the stability distributions of the physical-validity scenes, measured
with the protocol described below. Under gravity, the median object of every \dataset scene moves less than the 5\,mm
contact gap, with 0.07\,mm in the median scene and 1.0\,mm at the 90th percentile. In comparison, the median SAGE scene
moves 2.7\,mm and 12\% of SAGE scenes exceed the gap, while ProcTHOR objects do not move at all. No joint drifts in 81\%
of \dataset scenes, and on average 0.4\% of the joints of a scene drift, against 1.3\% for ProcTHOR and 6.1\% for
SceneSmith. SAGE scenes have no joints. The maximum penetration stays below 1\,mm in 98\% of \dataset scenes, with a
largest value of 11\,mm, against 90\% for ProcTHOR, 48\% for SceneSmith and 14\% for SAGE, whose median scene
penetrates by 33\,mm.
Among all \dataset scenes, 132 contain cables and 327 contain cloth. None of the datasets contains volumetric soft
bodies.

\paragraph{Annotation availability.}
A checkmark in \cref{tab:datasets} means that a dataset release provides the corresponding annotation or physics model,
even if it does not cover every object. Deformables refers to non-rigid physics models, such as cables and cloth. The
Grasp column requires a released library of physically validated grasps, and the Material column requires explicit
material-type labels.

\paragraph{Articulate3D.}
We use revision \texttt{6719983} of the public Hugging Face repository \texttt{INSAIT-Institute/Articulate3D} and count
all 237 released scans with paired part and articulation annotations (195 for training and 42 for validation). The
project page and proceedings describe 280 scenes~\cite{halacheva2025articulate3d}, of which we count the 237 that are
released with both annotations. These scans contain 3,108 top-level object labels, 13,228 segmented regions that belong
to objects with sub-parts, and 6,349 annotated rotations and translations. Density averages the ratio of instances to
volume over the 236 scans for which ScanNet++ provides a volume measurement. We mark mass as present because the release
documents mass estimates from object labels and bounding-box volumes. We apply the same definition, which accepts
estimates, to every row of the table.

\begin{figure*}[t]
  \centering
  \includegraphics[width=\textwidth]{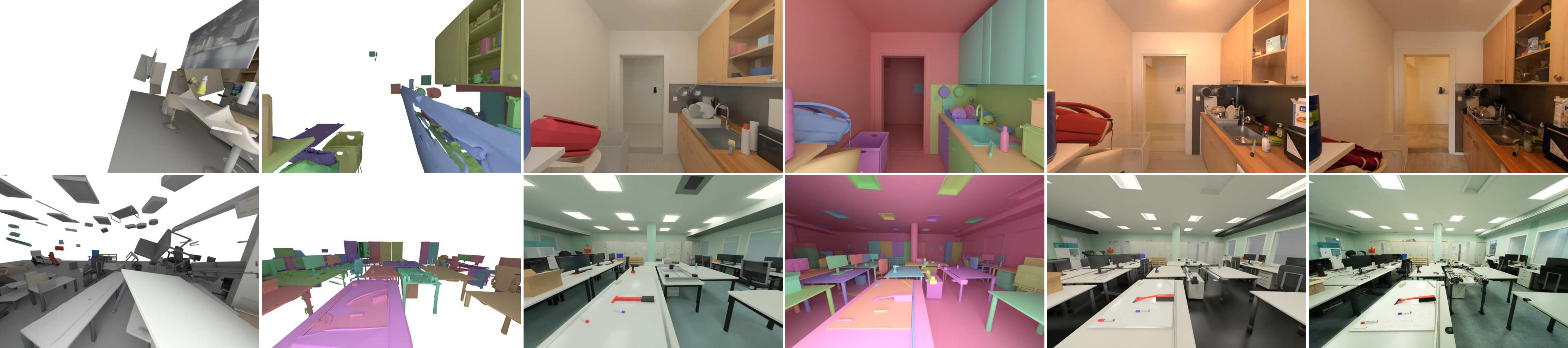}\par\vspace{2pt}
  {\footnotesize\newcommand\name[1]{\makebox[.16523\textwidth]{#1}}%
   \name{ReplicateAnyScene}\hfill\name{WorldSculpt-GT}\hfill\name{Direct agentic prompting}\hfill\name{Geometry (Ours)}\hfill\name{Ours}\hfill\name{GT}\par}
  \caption{\textbf{Additional reconstruction comparisons on held-out views.} Two further scenes, with the columns of \cref{fig:qualitative-comparison}.}
  \label{fig:supp-qualitative-comparison}
\end{figure*}

\paragraph{BEHAVIOR-1K.}
We use all 51 base scenes of the public BEHAVIOR-1K release 1.2.0rc4~\cite{li2023behavior1k} and recompute all counts
from this release. Instances exclude walls, floors and ceilings. Parts are the physical links of multi-link objects,
excluding virtual interaction links, and articulations are the enabled revolute and prismatic joints of each scene
instance. Density uses the bounds of the room shell, transformed by the stored scale and pose of each instance.

\paragraph{Physical evaluation.}
\label{sec:supp-dataset-physics}
\Cref{tab:scene-eval} compares the physical validity of \dataset with ProcTHOR-10K, SAGE-10K and SceneSmith under a
common evaluator, which runs double-precision MuJoCo on the CPU. Each scene is simulated from its initial pose for 10\,s
under gravity. A free body counts as stable if it moves by less than the 5\,mm contact gap and rotates by at most
0.01\,rad. A hinge counts as stable if it stays within 0.01\,rad of its initial angle, following
Artisan~\cite{cai2026artisan}. Stability is measured with all joints at their initial values.
To measure joint collisions, we move each limited joint on its own by 25\%, 50\%, 75\% and 100\% of the travel from its
initial value toward its farther limit. A collision is counted when a pair of geoms that did not penetrate before now
penetrates by more than 1\,mm, and the joint collision rate pools all these states. Elastic cables are held at their
initial shape as rigid capsules. Settled cloth and the objects resting on it are excluded from the stability measure.
As in \cref{tab:scene-eval}, each dataset contributes 100 scenes, and the scenes of the reference datasets are sampled
from their releases with seed 0. We convert SAGE-10K scenes with one body
per object at its released pose and mass, our convex decomposition for collision, the default MuJoCo friction and no
room doors. SceneSmith and ProcTHOR-10K scenes use their native MJCF files, with top-level bodies as objects. Scenes that
fail to simulate are reported separately and excluded from the rates.

\section{Additional Comparisons}
\label{sec:supp-accounting}

This section shows further qualitative comparisons and gives the exact definitions of the metrics in
\cref{tab:main-results}.

\paragraph{Qualitative results.}
\Cref{fig:supp-qualitative-comparison} shows two more scenes in the layout of \cref{fig:qualitative-comparison}. For the
qualitative comparison, we render the delivered surfaces of all methods under shared lighting and with a common display
transform, so that the differences come from the reconstructions and not from the rendering. Our columns in
\cref{fig:supp-qualitative-comparison} show the current reconstructions of these scenes, frozen and rendered by the same
evaluator but not scored, so they are newer than the reconstructions measured in \cref{tab:main-results}.

\paragraph{Evaluation protocol.}
All methods are scored by the same evaluator on the same scenes and inputs. WorldSculpt-GT receives GT masks and boxes
from the DSLR training views, so we report it separately from the methods that use predicted inputs. Each row of
\cref{tab:main-results} averages the same nine scenes of the validation split, for which all methods have results. A
dash marks a measurement that a method does not provide.
Appearance scores compare the appearance of each reconstruction with held-out DSLR photographs. ReplicateAnyScene is
scored with its delivered unlit textures. Our method builds and optimizes the scene lighting from the training
photographs and estimates one exposure per scene from the training views. Neither lighting nor exposure is fitted to the
held-out photographs.

\begin{figure*}[t]
  \centering
  \includegraphics[width=\textwidth]{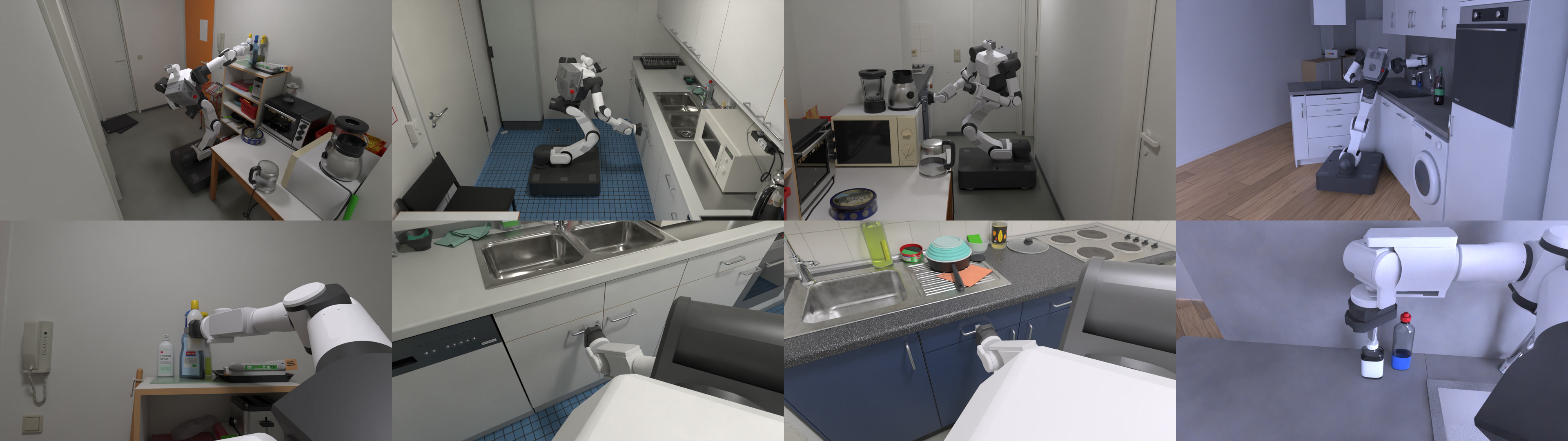}\par\vspace{2pt}
  {\footnotesize\newcommand\name[1]{\makebox[.25\textwidth]{#1}}\name{Pick and place}\name{Open}\name{Push}\name{Press}\par}
  \caption{\textbf{Robot manipulation tasks.} Middle frames of recorded RB-Y1 expert rollouts in reconstructed
  scenes, simulated in MuJoCo and rendered with Blender Cycles. Top: room view. Bottom: head-camera view.}
  \label{fig:robot-tasks}
\end{figure*}

\paragraph{Geometric distances.}
CD-obj.\ measures the unsquared distance from LiDAR samples to the nearest generated triangle. We draw 100,000 samples in
total and divide them equally among the object categories. Within a category, samples are area-weighted, and each
category contributes equally regardless of its size. Room structure is excluded from the reference categories, while the
distance is measured to the complete generated surface. CD-scene averages the one-way distance from the scan to the
nearest predicted surface over 100,000 area-weighted samples per surface. Neither metric aligns objects individually with
ICP, so both metrics include errors in object placement.

\paragraph{Physics, density and size.}
Art./inst.\ divides the number of declared movable joints, excluding base joints, by the number of
generated object instances. Density divides the number of generated object instances within the common evaluated scope
by a fixed scene volume, which is the same for every method. Size sums the native files that each method delivers, in
decimal MB. For our method, these are the object programs, final scene parameters, source assets and active textures
needed to compile the scene. Compiled meshes, simulator outputs, captured inputs, caches and logs are excluded, and assets
shared by repeated instances are counted once.

\section{Additional Ablations}
\label{sec:supp-ablations}

This section gives the setup of the agentic-workflow ablation in \cref{tab:pipeline-ablation} and reports a further
ablation on the depth source used for alignment.

\paragraph{Agentic workflow.}
\Cref{tab:pipeline-ablation} compares our method with direct agentic prompting and with variants that remove the agent
team or one of the visual, geometric and physical verifications. The ablation uses three scenes, sampled with seed 0
from the official validation split. Its scores therefore differ from those in \cref{tab:main-results}, which averages
nine scenes of this split. Direct agentic prompting receives the training photographs and cameras, but no DA3 depth, no
DINOv3 features, no object inventory and no object-program format. All other settings receive DA3 depth and remove only
the named component. Every setting must produce valid outputs and the required assets. All settings run within the same
maximum time and token budget of \$200 per scene, and our method is scored at this budget. Instance recall matches
predicted and reference boxes regardless of their labels, at an IoU of at least 0.25. Scene coverage is the share of the
scanned surface that lies within 5\,cm of the reconstruction.

\paragraph{Depth sources.}
\Cref{tab:alignment-diagnostic} compares alignment with different depth sources on one scene, where LiDAR is
available. We compare the poses and joints that the agent measures on its own with our fitted layouts and joints after
agent review, using depth from COLMAP~\cite{schoenberger2016sfm,schoenberger2016mvs}, DA3~\cite{depthanything3} or
LiDAR, with one revision per object program. Our fitting lowers CD-obj.\ from 3.12 to 2.67\,cm with DA3 and from 2.44
to 2.35\,cm with LiDAR. With the sparser COLMAP points, it raises CD-obj.\ from 2.67 to 2.89\,cm. LiDAR serves only for
evaluation, except in its own row.

\begin{table}[t]
  \centering
  \caption{\textbf{Alignment.} CD-obj.\ (cm)$\downarrow$\,/\,within 2\,cm (\%)$\uparrow$ for each depth source, with the best result in bold.
  Agent: poses and joints from the agent's own measurements. Layout (ours): our fitted poses and joints after agent review.}
  \label{tab:alignment-diagnostic}
  \footnotesize
  \setlength{\tabcolsep}{2pt}
  \begin{tabular*}{\columnwidth}{@{\extracolsep{\fill}}lcc@{}}
    \toprule
    Depth source & Agent & Layout (ours) \\
    \midrule
    COLMAP & \textbf{2.67}\,/\,\textbf{59.2} & 2.89\,/\,57.0 \\
    DA3 & 3.12\,/\,37.0 & \textbf{2.67}\,/\,\textbf{60.7} \\
    LiDAR & 2.44\,/\,63.1 & \textbf{2.35}\,/\,\textbf{66.8} \\
    \bottomrule
  \end{tabular*}
\end{table}

\section{Applications}

This section gives further details on the robot applications of \cref{sec:experiments}.

\subsection{Robot Manipulation}

\paragraph{Expert demonstrations.}
Since \dataset scenes contain labeled parts and articulated fixtures, they support manipulation tasks beyond picking.
\Cref{fig:robot-tasks} shows recorded RB-Y1 expert rollouts for four task types, namely picking and placing a bottle,
opening a cabinet door, pushing a drawer and pressing a soap pump. The motions are planned with cuRobo~\cite{curobo_v2_fast} through
MolmoSpaces~\cite{kim2026molmospaces} and executed in MuJoCo. These rollouts illustrate the tasks and do not measure
success rates.

\paragraph{Recorded policy rollouts.}
\label{sec:supp-policy-rollouts}
\Cref{fig:robot-policy} shows two zero-shot episodes of the released MolmoBot RB-Y1 multitask
checkpoint~\cite{deshpande2026molmobot}. The robot receives the instruction ``Pick up the mug'' in one scene
and ``Pick up the headphones'' in another. In both episodes, it lifts the object
and holds it until the end of the episode, which takes 31.5\,s for the mug and 10.7\,s for the headphones. These
episodes show that the policy runs in our scenes without scene-specific adaptation. They do not estimate a success rate
over the dataset, which we measure below.

\paragraph{Zero-shot policy evaluation.}
\label{sec:supp-zero-shot}
Since \dataset scenes keep the clutter and object arrangements of real indoor spaces, they are a closer proxy for the
real world than synthetic layouts and can serve as test environments for pretrained policies. To test this, we evaluate
MolmoBot~\cite{deshpande2026molmobot}, trained only on the synthetic scenes of MolmoSpaces~\cite{kim2026molmospaces}, on
mobile picking in \dataset, without any training on our scenes. We use about 180 pick episodes in 35 scenes and repeat
each episode with three seeds. The robot starts near the target object and must move its base and arm to pick it up. A
pick counts as successful if the object is lifted by 5\,cm and held for 2\,s. MolmoBot succeeds in roughly one in ten
attempts, and a typical attempt takes about 11\,s. Real clutter and object arrangements therefore remain hard for a
policy trained on synthetic layouts, and \dataset exposes such failures in simulation.

{
\small
\makeatletter
\providecommand{\mainbibcount}{0}
\renewcommand{\bibsection}{\section*{Supplementary References}}

\makeatother
}

\end{document}